\documentclass[letterpaper]{article} % DO NOT CHANGE THIS
\usepackage{aaai2027}  % DO NOT CHANGE THIS
\usepackage[hyphens]{url}  % DO NOT CHANGE THIS
\usepackage{graphicx} % DO NOT CHANGE THIS
\usepackage{natbib}  % DO NOT CHANGE THIS AND DO NOT ADD ANY OPTIONS TO IT
\usepackage{caption} % DO NOT CHANGE THIS AND DO NOT ADD ANY OPTIONS TO IT
\usepackage{algorithm}
\usepackage{algorithmic}

\usepackage{newfloat}
\usepackage{listings}
\DeclareCaptionStyle{ruled}{labelfont=normalfont,labelsep=colon,strut=off} % DO NOT CHANGE THIS
\floatstyle{ruled}
\newfloat{listing}{tb}{lst}{}
\floatname{listing}{Listing}

\usepackage{booktabs}

\usepackage{amssymb}
\usepackage{amsmath}
\usepackage{subcaption}
\usepackage{multirow}
\usepackage{tabularx}
\usepackage{makecell}
\usepackage{colortbl}
\usepackage{xcolor}
\usepackage[most]{tcolorbox}

\title{Build on Recall: Query-reusable Just-in-Time Construction \\for On-Device Agent Memory}
\author{
    Kuai Yu\textsuperscript{\rm 1,\rm 2},
    Shengwen Liang\textsuperscript{\rm 1}\corresponding
}
\affiliations{
    \textsuperscript{\rm 1}State Key Lab of Processors, Institute of Computing Technology, Chinese Academy of Sciences\\
    \textsuperscript{\rm 2}University of Chinese Academy of Sciences\\
    \{yukuai25e, liangshengwen\}@ict.ac.cn
}

\begin{document}

\maketitle

\begin{abstract}
Agent memory is a key component of modern agentic systems. Existing agent memory typically involves three parts: memory construction, retrieval, and answer generation. Among them, memory construction often relies on multiple LLM calls to organize memory histories, introducing substantial time and token overhead. While this design can leverage powerful serving models to maintain high-quality long-term memories, it becomes costly when deployed on-device. On edge devices, token computation directly translates into repeated forward passes on local accelerators such as NPUs, increasing energy consumption and occupying limited system resources.

To address these issues, we propose a just-in-time construction framework for agent memory. Instead of eagerly constructing memories when they are written into the memory store, we store raw memory regions with zero LLM cost to preserve the original information. Memory construction is performed on demand only after the query triggers memory regions, and the constructed long-term memory is retained for future reuse. This design exploits the locality and reusability of memory access. In addition, we introduce a prefix-aligned construction-answering pipeline that decouples answering and memory construction, and moves construction out of the end-to-end critical path. By organizing the contexts of the two LLM calls with a shared prefix, the construction task can reuse the KV cache generated during answering, substantially reducing its prefill computation cost and user-visible latency. Experiments across six datasets from three long-term memory benchmarks demonstrate that our approach generalizes across diverse workloads and scales, substantially reducing construction cost and response latency while maintaining strong answer accuracy.
Code is available at \url{https://github.com/N-E-E/Build-On-Recall}.
\end{abstract}

\section{1 \quad Introduction}

As LLM agents evolve into long-running personal systems, privacy, latency, and personalization requirements are increasingly driving agentic workloads toward on-device deployment. These devices continuously accumulate heterogeneous user traces, such as conversations, schedules, and application activities, whose volume quickly exceeds the finite context window of an LLM. Agent memory is therefore essential for preserving and retrieving relevant information across long-term interactions.

\begin{figure}[t]
    \centering
    \includegraphics[width=\columnwidth]{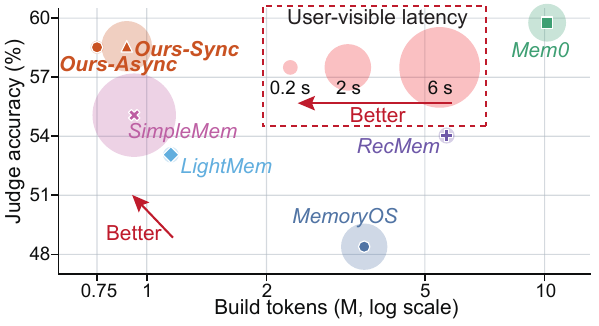}
    \caption{Accuracy, Token-efficiency and Time-efficiency of different methods measured on LoCoMo dataset\cite{locomo}.}
    \label{intro-overview}
\end{figure}

Existing Agent Memory Systems (AMSs), such as Mem0\cite{mem0}, MemoryOS\cite{memoryos}, and A-Mem\cite{A-mem}, use LLMs to transform raw interaction histories into compact and continuously updated memories. A typical AMS consists of three stages: construction, retrieval, and answering. Construction eagerly processes incoming records through operations like extraction, consolidation, and updating, often involving multiple LLM calls. Retrieval selects relevant memory entries for an incoming query, and answering generates the final response from the retrieved context, typically with one additional LLM call. With powerful cloud-hosted models and abundant compute resources, this pipeline can maintain high-quality long-term memory.

Deploying the same pipeline on personal devices, however, introduces three challenges. \textbf{First}, on-device agents commonly rely on small models, whose limited reasoning power may degrade the quality of complex memory construction, whose quality highly depends on LLM capability. \textbf{Second}, memory construction becomes a first-order system cost on end devices. Transforming a continuously growing interaction history into persistent memory introduces additional LLM prefill and generation
beyond answer inference. Even when each region is constructed with a single LLM call, this cost accumulates with the amount of history
processed, consuming local accelerator time and energy while competing with other on-device AI workloads.\textbf{Third}, user-visible response latency, measured from query arrival to answer completion, directly affects interactivity. Therefore, construction overhead cannot simply be shifted onto the query critical path. These challenges call for an efficiency-first on-device AMS that substantially reduce token and latency overhead while preserving memory accuracy.

Existing AMS\cite{mem0, memoryos, A-mem}, primarily focus on how memories should be represented, organized to maximize long-term memory quality. However, they eagerly process incoming interaction, resulting in substantial construction-token overhead. Recent studies have begun to improve AMS efficiency. Several works\cite{lightmem, simplemem, recmem} reduce token cost through compression, aggregation, or selective consolidation. Nevertheless, their decisions are made before downstream queries are observed, relying on content feature or recurrence for future utility. Such signals may not align with actual access demand, and their savings can vary significantly across workloads. Other works\cite{budgetmem,defermem} instead construct query-conditioned memory. While this tailors memory to the current request, the constructed representation is transient and must be regenerated for each query, placing additional memory processing on the response critical path. Consequently, existing approaches still struggle to jointly preserve memory quality while achieving low construction token cost and low response latency, limiting their suitability for on-device deployment.

To address the challenges mentioned above, we propose \textit{\textbf{Build on Recall}}, a just-in-time memory construction framework that reduces token and latency overhead while preserving memory accuracy. Our key insight is that memory access in on-device agent workloads is both selective and reusable: each query typically accesses only a portion of the accumulated history, while different queries often revisit overlapping memory regions. Eager construction ignores this access pattern and processes all incoming interactions before their future utility is known.

\textit{Build on Recall} consists of two key designs. First, just-in-time construction retains incoming interactions as raw records and defers expensive LLM-based construction until query access reveals their actual utility. This avoids unnecessary construction while amortizing its cost through future reuse. Second, a prefix-aligned answer–construction pipeline decouples user-visible answering from construction and exposes their shared context for KV-cache reuse. This keeps construction off the response critical path and substantially reduces its incremental prefill overhead.

In summary, our contribution include:
\begin{itemize}
    \item We present Build on Recall, an efficiency-first agent memory system specifically designed for on-device personal agents. By combining just-in-time construction with prefix-aligned answer-construct pipeline, it reduces both cumulative construction cost and user-visible latency while preserving memory accuracy. Fig.~\ref{intro-overview} provides an intuitive comparison of our approach with existing AMSs.
    \item We propose just-in-time construction, which triggers memory construction based on query access and amortizes its cost through cross-query reuse.
    \item We design a prefix-aligned answer–construction pipeline that moves construction off the response critical path and reuses answering KV caches to reduce redundant prefill.
    \item Experiments across six datasets from three long-term memory benchmarks demonstrate that our approach generalizes across diverse memory operations and history scales. It achieves the lowest construction cost while maintaining competitive accuracy, with sub-second response latency on both primary benchmarks.
\end{itemize}

\section{2\quad Related Works}

\textbf{Efficient agent memory systems}. AMSs~\cite{memoryos,mem0,A-mem, memorybank,memgpt} use LLMs to transform interaction histories into compact, persistent memory beyond the context window. Except designing memory organizations, recent studies have begun to reduce the token and latency overhead of memory construction. LightMem~\cite{lightmem} reduces construction cost through pre-compression, topic-based aggregation, and asynchronous execution. SimpleMem~\cite{simplemem} applies an LLM-based semantic judge over interactions and constructs memory only for those considered informative. More works\cite{memrouter,D-mem,A-mac,retain-or-consolidate,sage, RF-mem} similarly gate whether incoming information should undergo construction. RecMem~\cite{recmem} further incorporates cross-region recurrence, triggering consolidation only after a sufficient number of semantically related context have accumulated. However, these methods essentially rely on prior strategies to estimate future memory utility, which may either discard critical information or provide unstable token savings across workloads. BudgetMem and DeferMem~\cite{budgetmem,defermem} use query-conditioned models to reduce the token and processing cost of the context supplied to the current answer. However, they only optimize transient answer inputs, without constructing persistent memory.

\textbf{KV Cache for Agentic Workloads}. KV cache\cite{paged-attention} stores the key–value states computed during prefill and reuses them in subsequent decoding, avoiding repeated computation over previous tokens. Recent studies extend this reuse to agentic workflows. DBC~\cite{dont-break-cache} analyzes how tool outputs and prompt ordering affect prefix-cache reuse in long-horizon agentic tasks. Agent-X~\cite{agent-x} reorganizes prompts to improve cache reuse across consecutive reasoning and tool-use calls on edge devices. KVFlow and PBKV~\cite{kvflow,pbkv} optimize KV-cache eviction, offloading, and prefetching to improve agent-serving latency and throughput, while IntentKV and MemDecay~\cite{intentkv,memdecay} manage the long-term retention of KV states to sustain reuse across evolving workflow. Together, these studies demonstrate that the structured execution of agentic workloads exposes substantial opportunities through KV-cache optimization. They motivate us to explore deterministic KV-cache reuse opportunities within AMS pipeline.
\section{3\quad Method}

% \begin{figure}[t]
%     \centering
%     \begin{subfigure}[t]{0.48\columnwidth}
%         \centering
%         \includegraphics[width=\linewidth]{Figures/paper_aligned_region_access_frequency.pdf}
%         \caption{First result.}
%         \label{fig:result-a}
%     \end{subfigure}
%     \hfill
%     \begin{subfigure}[t]{0.48\columnwidth}
%         \centering
%         \includegraphics[width=\linewidth]{Figures/paper_aligned_compilation_cost.pdf}
%         \caption{Second result.}
%         \label{fig:result-b}
%     \end{subfigure}
%     \caption{Comparison of the two results.}
%     \label{fig:comparison}
% \end{figure}

\subsection{3.1\quad Preliminaries and Problem Setup}

Let the accumulated interaction history and the constructed memory bank be denoted as
\begin{equation}
    \mathcal{R}_n = \{r_1, r_2, \ldots, r_n\},
    \
    \mathcal{M}_i = \{m_1, m_2, \ldots, m_{N_i}\},
\end{equation}
where $\mathcal{R}_n$ contains $n$ raw memory regions, and
$\mathcal{M}_i$ denotes the constructed memory bank after processing the first $i$ regions. A memory region $r_i$ is an abstract organization unit of the interaction history, which may correspond to a text chunk, a dialogue pair, or a node in a structured representation.

The construction stage transforms incoming regions and maintains the memory bank as
\begin{equation}
    \mathcal{M}_i =
    \begin{cases}
        f_{\mathrm{con}}
        \left(r_i, \mathcal{M}_{i-1}, \mathcal{R}_{i-1}\right),
        & b_i = 1, \\[2pt]
        \mathcal{M}_{i-1},
        & b_i = 0,
    \end{cases}
\end{equation}
where $f_{\mathrm{con}}$ abstracts memory operations such as extraction, compression, consolidation, and update. It may condition on both the existing memory bank and previous interaction history, and may involve multiple LLM
calls.

The binary decision
\begin{equation}
    b_i =
    g\left(r_i, \mathcal{M}_{i-1}, \mathcal{R}_{i-1}\right)
    \in \{0,1\}
\end{equation}
determines whether region $r_i$ undergoes LLM-based construction.
Conventional eager AMSs set $b_i=1$ for every incoming region, while efficiency-oriented methods may selectively invoke construction using
predefined or learned policies. The cumulative construction cost is
\begin{equation}
    C_{\mathrm{con}}
    =
    \sum_{i=1}^{n}
    b_i\,c_{\mathrm{con}}(r_i),
\end{equation}
where $c_{\mathrm{con}}(r_i)$ denotes the token or computation cost associated with constructing region $r_i$.

Given the $t$-th user query $q_t$, retrieval and answering are formulated as
\begin{equation}
    \mathcal{E}_t =
    f_{\mathrm{ret}}\left(q_t, \mathcal{M}_n\right),
    \quad
    o_t =
    \mathrm{LLM}_{\mathrm{ans}}
    \left(q_t, \mathcal{E}_t\right),
\end{equation}
where $\mathcal{E}_t$ is the retrieved memory representation and $o_t$ is the final answer.

\subsection{3.2\quad Just-in-time Construction}

We first profile the construction utility of different memory regions. Specifically, we implement a memory system based on SimpleMem\cite{simplemem}, but disable its window-level gating and eagerly construct a memory entry for every region. We then process all queries using top-8 embedding-based retrieval and trace each retrieved entry back to its source region.

\begin{figure}[t]
    \centering
    \includegraphics[width=\columnwidth]{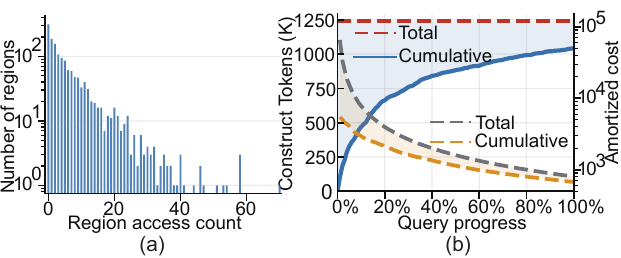}
    \caption{Region access and cost on LoCoMo. (a) Distribution of region access frequency. (b) Cumulative construction cost and amortized cost as queries progress.}
    \label{motivation-reuse}
\end{figure}

As shown in Fig.~\ref{motivation-reuse}(a), memory accesses exhibit a clear long-tail distribution. Among the 1,482 regions in the full LoCoMo dataset, 78.4\% are accessed fewer than ten times, including 21.3\% that are never accessed. In contrast, the most frequently accessed 10\% of regions account for 42.8\% of all accesses. This skew indicates that construction utility varies substantially across regions: \textbf{constructing cold regions may provide little benefit, whereas the construction cost of hot regions can be amortized over repeated accesses}.

To quantify this observation, we replay the query sequence using the recorded retrieval traces and construction costs. For each query, we accumulate the construction cost of regions that are activated for the first time. Fig.~\ref{motivation-reuse}(b) compares this cumulative cost with the total cost, and also reports the amortized cost, which is measured by:
$$
A_{\mathrm{cum}}(q)=\frac{\sum_{r\in U(q)} c_r}{q},
\qquad
A_{\mathrm{tot}}(q)=\frac{\sum_{r\in\mathcal{R}} c_r}{q}
$$
where $U(q)$ denotes the regions first activated by $q$, $\mathcal{R}$ is the full region set, and $c_r$ is the construction token cost of region $r$. Results demonstate that the cumulative cost reaches only 37.8\% of the total cost after the first 10\% of queries, and remains 29.0\% and 16.2\% lower after processing 50\% and all queries, respectively. Meanwhile, the amortized cost decreases as previously activated regions are repeatedly accessed, indicating substantial opportunities to avoid unnecessary construction and reuse constructed memories across queries.

Based on the above observation, we propose \textit{just-in-time construction}, which materializes a memory region only after its utility is demonstrated by an actual query. This converts the corpus-wide construction cost into an incremental, access-driven cost. As more queries are processed, the constructed memory gradually expands, allowing an increasing fraction of future accesses to reuse persistent entries while amortizing the one-time construction cost of each region.

\begin{figure*}[t]
    \centering
    \includegraphics[width=\textwidth]{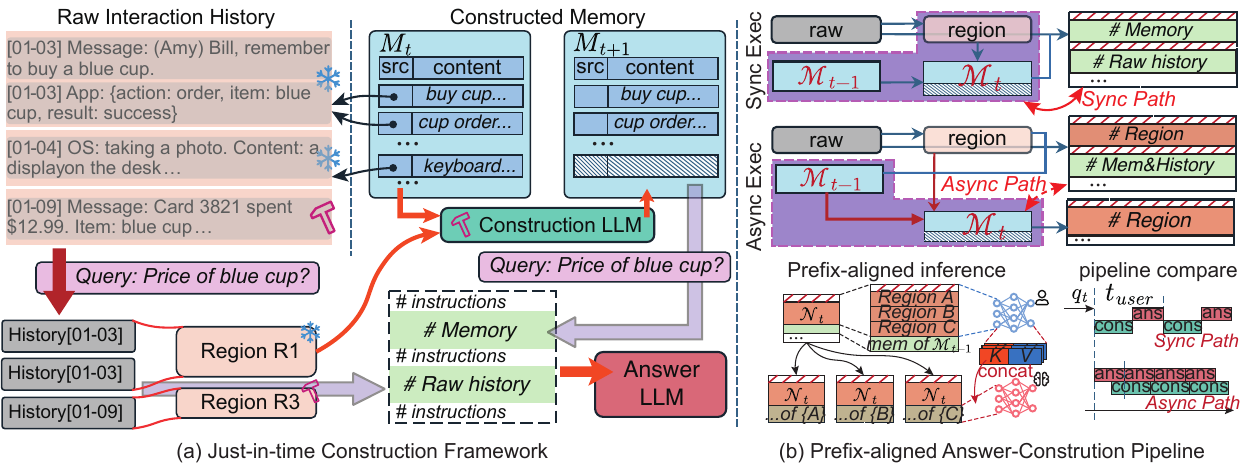}
    \caption{Overview of our framework.}
    \label{algorithm-design}
\end{figure*}

Unlike prior gating methods that estimate a region's utility before observing any downstream query, we use the arriving query as posterior evidence of actual demand. Let $z_{t,r}\in{\{0,1}\}$ indicate whether region $r$ is useful for answering query $q_t$. Prior gating can be viewed as estimating a query-independent utility,

$$
p\left(z_r=1 \mid r,\mathcal{R}_n\right),
$$

whereas we conditions the utility estimate on the actual query and the current memory state,

$$
p_t(r)=p\left(
z_{t,r}=1
\mid
q_t,r,\mathcal{M}_{t-1},\mathcal{R}_n
\right).
$$

In practice, this posterior demand is instantiated by retrieval. 
Let $\operatorname{Ret}(q_t,\mathcal{R}_n,\mathcal{M}_{t-1})$ denote the retrieval results for query $q_t$, and let $\phi(\cdot)$ map the retrieved fine-grained records to their source regions. The regions activated by $q_t$ are therefore:

$$
\mathcal{A}_t=\phi\left(
\operatorname{Ret}
\left(q_t,\mathcal{R}_n,\mathcal{M}_{t-1}\right)
\right),
\quad
\mathcal{N}_t=\mathcal{A}_t\setminus\mathcal{C}_{t-1},
$$

where $\mathcal{C}_{t-1}$ denotes the regions constructed before $q_t$. We then materialize only the newly activated regions and update the persistent memory as

$$
\mathcal{M}_t=\mathcal{M}_{t-1}
\cup
\bigcup_{r\in\mathcal{N}_t}
f_{\mathrm{con}}
\left(r,\mathcal{M}_{t-1},\mathcal{R}_n\right),
\;
\mathcal{C}_t=\mathcal{C}_{t-1}\cup\mathcal{N}_t.
$$

Here, retrieval by $q_t$ determines whether a region has demonstrated sufficient utility to be constructed, and $f_{\mathrm{con}}$ may generate one or multiple memory entries from each activated region. Our framework, demenstrated in Fig.~\ref{algorithm-design}(a), consists of the following three components:

\begin{table*}[t]
\centering

\small
\setlength{\tabcolsep}{4.5pt}
\renewcommand{\arraystretch}{1.08}

\begin{tabular*}{\textwidth}{
    @{\extracolsep{\fill}}
    l l
    c c c
    c c c
    c
}
\toprule
\multirow{2}{*}{Dataset}
& \multirow{2}{*}{Method}
& \multicolumn{3}{c}{Accuracy $\uparrow$}
& \multicolumn{3}{c}{Token Efficiency $\downarrow$}
& \multicolumn{1}{c}{Time Efficiency $\downarrow$}
\\
\cmidrule(lr){3-5}
\cmidrule(lr){6-8}
\cmidrule(lr){9-9}
&
& LLM-Judge
& F1
& BLEU-1
& Build Cost
& Answer Cost
& Build Calls
& E2E Latency (s)
\\
\midrule

\multirow{7}{*}{LoCoMo}
& MemoryOS
& 0.4844
& 0.3331
& 0.2851
& 3.52M
& 7.16M
& 11.2K
& 1.98
\\

& Mem0
& \textbf{0.6019}
& 0.4185
& 0.2939
& 10.15M
& 2.73M
& 6.0K
& 1.32
\\

& LightMem
& 0.5227
& 0.3735
& 0.3152
& 1.15M
& 2.91M
& \textbf{0.5K}
& \underline{0.23}
\\

& RecMem
& 0.5429
& 0.3300
& 0.2796
& 5.67M
& 3.67M
& --
& 0.24
\\

& SimpleMem
& 0.5539
& 0.3381
& 0.2918
& 0.93M
& 19.67M
& 8.2K
& 6.42
\\

& Ours-Sync
& 0.5831
& \underline{0.4610}
& \underline{0.4020}
& \underline{0.76M}
& \textbf{1.50M}
& \underline{1.3K}
& 2.55
\\

& Ours-Async
& \underline{0.5851}
& \textbf{0.4702}
& \textbf{0.4070}
& \textbf{0.75M}
& \underline{1.97M}
& \underline{1.3K}
& \textbf{0.16}
\\

\midrule

\multirow{7}{*}{LifeBench}
& MemoryOS
& --
& --
& --
& --
& --
& --
& --
\\

& Mem0
& \textbf{0.5202}
& 0.3419
& 0.2981
& 23.45M
& \textbf{3.33M}
& 8.5K
& 1.35
\\

& LightMem
& 0.2252
& 0.2348
& 0.2041
& 41.14M
& 6.18M
& \underline{7.2K}
& 0.92
\\

& RecMem
& 0.4368
& 0.3255
& 0.2840
& 92.04M
& \underline{3.33M}
& 31.2K
& \textbf{0.80}
\\

& SimpleMem
& \underline{0.5057}
& \underline{0.3435}
& \underline{0.2988}
& 31.84M
& 16.95M
& 15.9K
& 8.31
\\

& Ours-Sync
& 0.4833
& \textbf{0.3453}
& \textbf{0.3022}
& \underline{3.62M}
& 4.02M
& \textbf{5.3K}
& 4.75
\\

& Ours-Async
& 0.4873
& 0.3425
& 0.2971
& \textbf{2.39M}
& 5.20M
& \textbf{5.3K}
& \underline{0.83}
\\

\bottomrule
\end{tabular*}

\caption{Overall comparison on LoCoMo and LifeBench.
Higher is better for accuracy metrics, while lower is better for
token and time efficiency. Best and second-best results are marked in bold and underlined, respectively. Note: MemoryOS is omitted on LifeBench: construction and updates took approx. 8.4 hours for one sample, making full evaluation impractical.}

\label{tab:overall_results}
\end{table*}

\begin{table*}[t]
\centering
\small
\setlength{\tabcolsep}{4pt}
\renewcommand{\arraystretch}{1.08}
\begin{tabular*}{\textwidth}{@{\extracolsep{\fill}}llcccccc@{}}
\toprule
\multirow{2}{*}{Dataset} & \multirow{2}{*}{Method}
& \multicolumn{3}{c}{Accuracy $\uparrow$}
& \multirow{2}{*}{Latency (s) $\downarrow$}
& \multicolumn{2}{c}{Energy (kJ/sample) $\downarrow$} \\
\cmidrule(lr){3-5}\cmidrule(lr){7-8}
& & LLM-Judge & F1 & BLEU-1 & & Build & Total \\
\midrule
\multirow{3}{*}{LoCoMo}
& Eager & 0.5766 & 0.4212 & 0.3652 & 0.87 & 32.22 & 37.26 \\
& Sync & 0.5747 & 0.4184 & 0.3618 & 9.50 & 32.37 & 37.02 \\
& Async & 0.5539 & 0.4249 & 0.3630 & 1.00 & 31.22 & 36.76 \\
\midrule
\multirow{3}{*}{LifeBench}
& Eager & 0.5237 & 0.3451 & 0.3001 & 3.25 & 240.75 & 261.23 \\
& Sync & 0.4918 & 0.3388 & 0.2953 & 17.19 & 67.03 & 87.38 \\
& Async & 0.4958 & 0.3306 & 0.2878 & 3.98 & 66.25 & 90.89 \\
\bottomrule
\end{tabular*}
\caption{On-device comparison on LoCoMo and LifeBench.}
\label{tab:orin_results}
\end{table*}

\textbf{Multi-resolution memory organization}. We preserve the interaction history at two resolutions. Fine-grained interaction records retain the original evidence, while adjacent records are grouped into bounded memory regions according to semantic or structural boundaries. Each fine-grained record maintains its corresponding region identifier. The region serves as the unit of construction and cross-query reuse: constructing individual records would provide limited reuse, whereas excessively large regions would introduce irrelevant context and increase construction cost. Boundary-aware grouping therefore provides a stable reuse granularity while keeping the input length of each construction operation bounded.

\textbf{Query-time constructor}. Initially, all regions remain in their raw form and $\mathcal{M}_0$ is empty. When a query retrieves fine-grained records, their corresponding regions are activated. The constructor processes only activated regions that are absent from $\mathcal{C}_{t-1}$, appends the generated entries to $\mathcal{M}_t$, and records their source region identifiers. Consequently, the system progressively transitions from raw-history access to constructed-memory reuse as queries accumulate.

In our implementation, we adopt an add-only memory organization: each region is materialized once, and newly constructed entries are appended without invoking additional LLM calls to decide deletion, conflict resolution, or in-place updates. This design avoids introducing editing overhead into the construction process and isolates the benefit of just-in-time scheduling. The triggering mechanism itself is orthogonal to the underlying editing policy. Systems requiring memory revision can additionally maintain logical deletion markers or version pointers and periodically reclaim obsolete entries without changing the JIT construction workflow.

\textbf{Hybrid retrieval}.At each query, we retrieve from both the constructed memory and the preserved fine-grained history. The constructed-memory branch provides compact and reusable information for previously activated regions, while the raw-history branch is assigned a bounded token budget to preserve details that may be omitted during construction. The latter also identifies the source regions to be activated by the current query. This hybrid design supports early queries before sufficient memory has been constructed and maintains access to original evidence as the constructed memory gradually evolves.

\subsection{3.3 \quad Prefix-Aligned Answer--Construction Pipeline}

A JIT workflow constructs newly activated regions, updates the memory, and then performs retrieval for answering. This places construction directly on the response critical path, causing substantial user-visible latency, especially during cold start when many regions remain unconstructed.

We therefore decouple answering from construction. For query $q_t$, the answer model retrieves from the currently available constructed memory $\mathcal{M}_{t-1}$ and directly includes the raw content of newly activated regions $\mathcal{N}_t$. The latter supplies information that has not yet been materialized into memory, allowing the current query to be answered without waiting for $\mathcal{M}_t$. Redundant fine-grained records already covered by these regions are removed before assembling the answer context.

However, naïve decoupling repeatedly prefills the same activated regions for both answering and construction. Let $N$ denote their raw token length and $N_1$ the length of the resulting memory entries. The region-related computation is approximately

$$
C_{\mathrm{serial}}\approx N+2N_1
$$
$$
C_{\mathrm{decoupled}}\approx2N+N_1
$$
$$
C_{\mathrm{aligned}}\approx N+N_1+\epsilon
$$

where $\epsilon$ is the short task-specific suffix. Since $N\gg N_1$, duplicated raw-region prefill can outweigh the latency benefit of decoupling.

As shown in Fig.~\ref{algorithm-design}(b), to avoid this duplication, we design prefix-aligned prompts for answering and construction. Newly activated regions are placed at the beginning of both prompts in the same canonical order, followed by their task-specific instructions. The KV cache produced during answer prefill can therefore be reused by subsequent construction calls, largely reducing construction to suffix processing and memory-entry decoding.

Answering is prioritized, while newly activated regions are queued for construction. Once completed, their entries are committed to persistent memory and become available to later queries. As shown in Fig.~\ref{algorithm-design}(b), if another query arrives before construction finishes, it can still use the corresponding raw regions without synchronization. This forms a cross-query pipeline that removes construction from the response path while preserving complete evidence for answering. Additional implementation details are provided in Appendix~\ref{app:method}.

\section{4\quad Experiments}

\subsection{4.1\quad Experiment Setup}

\subsubsection{Datasets and baselines.}
We evaluate three long-term memory benchmarks to cover complementary workload formats and history scales. LoCoMo\cite{locomo} and LifeBench\cite{lifebench} serve as our primary workloads, representing multi-session conversational memory and year-long heterogeneous personal traces, respectively, and thus evaluate our method under distinct history structures and access patterns. We further include LongMemEval-S\cite{longmemeval}, Fact-SH, DetectiveQA\cite{detectiveqa} and EventQA from MemoryAgentBench\cite{memoryagentbench} to test general ability. We compare against Mem0\cite{mem0} and MemoryOS\cite{memoryos}, and three recent efficiency-oriented methods, LightMem\cite{lightmem}, RecMem\cite{recmem}, and SimpleMem\cite{simplemem}. Desktop experiments use Qwen3-4B\cite{qwen3} served by vLLM~0.13.0\cite{paged-attention} on a single NVIDIA RTX~4090, and all embedding-based retrieval uses BGE-M3\cite{bge-m3}.

\subsubsection{On-device evaluation.}
We additionally evaluate on Jetson AGX Orin in 50\,W mode, using INT4-AWQ Qwen3-4B with TensorRT-Edge-LLM. Energy integrates onboard power readings sampled every 0.1\,s and is reported in kJ/sample.

\subsubsection{Metrics.}
We evaluate each method along three dimensions.
For \textit{accuracy}, we report LLM-judged accuracy using DeepSeek-V4.1-Flash-1017 with thinking disabled, F1, and BLEU-1\cite{bleu} on LoCoMo and LifeBench, and follow the official metric for each MemoryAgentBench task.
For \textit{token efficiency}, we report construction cost, answer cost, and the number of construction calls. Construction and answer costs are measured as kv-cache-aware processed tokens, including uncached prefill tokens and decoded tokens from the corresponding LLM calls.
For \textit{time efficiency}, we report end-to-end latency from query
arrival to answer completion. We use the same judge prompt for all methods.

\subsubsection{Implementation and alignment.}
We align common components across methods wherever their original
mechanisms permit, including the backbone model, embedding model, and evaluation prompt. Since different methods operate on different memory granularities, we align retrieval by context token budget rather than enforcing the same top-$K$. 

Additional experimental details and results are provided in Appendices~\ref{app:experiments} and~\ref{app:additional_experiments}.

\subsection{4.2\quad Overall Results}

Table~\ref{tab:overall_results} reports the overall results on LoCoMo and LifeBench. Our methods achieve the best F1 and BLEU-1 scores on both datasets while maintaining competitive LLM-judge accuracy. Sync and Async retain comparable judge accuracy on both workloads, showing that moving construction off the answer path preserves answer quality.

Our approach also provides strong construction efficiency across the two workloads. Ours-Async achieves the lowest build cost on both datasets. In contrast, several existing methods exhibit substantial increases in construction cost on the longer and noisier LifeBench histories. Our method consistently balances memory quality and construction overhead.

The comparison between Ours-Sync and Ours-Async validates the prefix-aligned pipeline. Ours-Async preserves accuracy comparable to Ours-Sync, but reduces end-to-end latency from 2.55s to 0.16s on LoCoMo and from 4.75s to 0.83s on LifeBench. These results demonstrate that decoupling construction from answering effectively removes memory construction from the user-visible path.

\textbf{On-device performance.} Table~\ref{tab:orin_results} further validates our approach on Jetson AGX Orin. On LoCoMo, where most regions are eventually accessed, the energy savings are limited. On LifeBench, Async reduces construction energy consumption by 72.5\%, respectively, compared with Eager, while achieving a $4.32\times$ latency speedup over Sync, demonstrating the practical benefits of JIT construction on devices.

\subsection{4.3\quad Ablation Study}

\begin{table}[t]
\centering
\small
\setlength{\tabcolsep}{2.5pt}
\renewcommand{\arraystretch}{1.08}
\begin{tabular*}{\columnwidth}{@{\extracolsep{\fill}}lccccc@{}}
\toprule
\multirow{2}{*}{Method} & \multirow{2}{*}{Acc. $\uparrow$}
& \multicolumn{3}{c}{Token cost (M) $\downarrow$}
& \multirow{2}{*}{\makecell{Latency\\(s) $\downarrow$}} \\
\cmidrule(lr){3-5}
& & Build & Answer & Total & \\
\midrule
\rowcolor{gray!12}
\multicolumn{6}{l}{\textbf{LoCoMo}} \\
Eager & 0.585 & 0.82 & 1.50 & 2.32 & 0.15 \\
Sync & 0.583 & 0.76 & 1.50 & \textbf{2.26} & 2.55 \\
Async & 0.585 & \textbf{0.75} & 1.97 & 2.72 & 0.16 \\
Async w/o PA & 0.589 & 1.12 & 1.98 & 3.11 & 0.16 \\
\midrule
\rowcolor{gray!12}
\multicolumn{6}{l}{\textbf{LifeBench}} \\
Eager & 0.513 & 13.58 & 3.71 & 17.29 & 0.72 \\
Sync & 0.483 & 3.62 & 4.02 & 7.64 & 4.75 \\
Async & 0.487 & \textbf{2.39} & 5.20 & \textbf{7.60} & 0.83 \\
Async w/o PA & 0.490 & 4.90 & 5.23 & 10.13 & 0.81 \\
\bottomrule
\end{tabular*}
\caption{Sync/Async scheduling and prefix-alignment (PA) ablation. Async w/o PA removes prefix alignment.}
\label{tab:ablation}
\end{table}

Table~\ref{tab:ablation} shows that JIT construction, asynchronous scheduling, and prefix alignment address complementary sources of overhead. On LifeBench, constructing only demanded regions reduces total token cost by 56.1\%, demonstrating that JIT construction avoids unnecessary work rather than merely postponing it. Prefix alignment further reduces Async's total cost by 12.4--25.0\% across the two datasets with little change in accuracy, confirming its role in eliminating redundant prefill. On LifeBench, Async consequently retains total cost comparable to Sync while reducing response latency, close to Eager's 0.72\,s. In LoCoMo, queries eventually access most memory regions, limiting avoided construction, while raw context answering adds cost. LifeBench more closely reflects our target personal-agent setting, where queries selectively revisit a long, heterogeneous history, leaving substantial construction unnecessary. Across both workloads, asynchronous scheduling provides near-eager responsiveness and prefix alignment reduces redundant prefill.

\subsubsection{Effect of query spacing.}
\begin{figure}[t]
    \centering
    \includegraphics[width=\columnwidth]{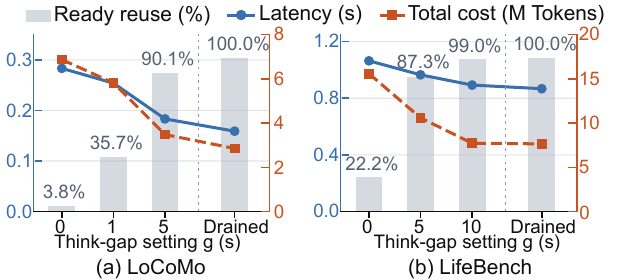}
    \caption{Effect of query gaps on asynchronous scheduling.}
    \label{fig:query_gap}
\end{figure}

We further evaluates async scheduling under different query intervals to assess its suitability for turn-based agents. We simulate by issuing each query $g$ seconds between queries, while FIFO construction runs concurrently on the same RTX~4090. Results in Figure~\ref{fig:query_gap} demonstrate that back-to-back queries ($g=0$) delay memory readiness and increase response latency. However, with a 5-second gap, ready reuse recovers to 90.1\% on LoCoMo and 87.3\% on LifeBench while latency and total cost falls to drained reference level. This supports the intended turn-based personal-agent or edge device setting.

\subsection{4.4\quad Method Robustness}

\begin{figure}[t]
    \centering
    \includegraphics[width=\columnwidth]{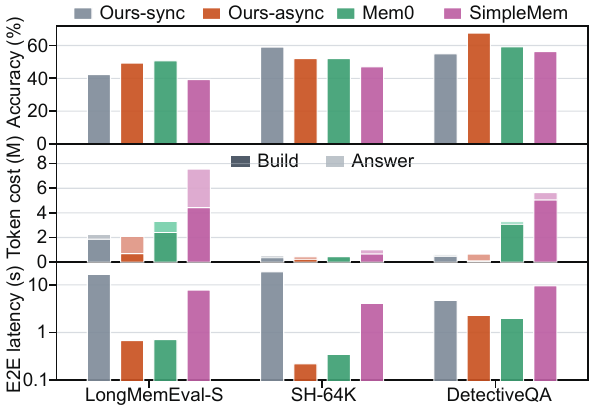}
    \caption{Method robustness across agent-memory workloads.}
    \label{robust-overview}
\end{figure}

\subsubsection{Robustness across workloads}
Figure.~\ref{robust-overview} evaluates our method on LongMemEval-S, SH-64K, and DetectiveQA. \textit{Ours-Async} achieves the highest average accuracy of 56.3\% across the three workloads. It matches \textit{Mem0} on SH-64K, remains within 1.4\% on LongMemEval-S, and outperforms it by 8.4\% on DetectiveQA. Compared with \textit{Ours-Sync}, \textit{Ours-Async} improves average accuracy by 4.2\%, showing that moving memory construction off the synchronous query path does not systematically compromise answer quality. \textit{Ours-Async} also reduces total token cost relative to \textit{Mem0} by 20.8--80.4\% and accelerates end-to-end execution over Ours-Sync by 2.1$\times$--85.2$\times$. These results demonstrate that our design remains effective across workloads with different memory lengths, query distributions, and reasoning requirements.

\begin{figure}[t]
    \centering
    \includegraphics[width=\columnwidth]{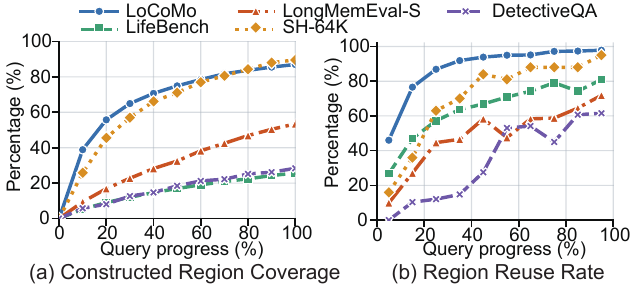}
    \caption{Dynamic statistics over query progress.}
    \label{robust-metrics}
\end{figure}

Figure~\ref{robust-metrics} shows how region reuse and construction coverage evolve over query progress. Region reuse exhibits a clear upward trend as queries progress, showing that the initial construction cost is increasingly amortized over later accesses. Meanwhile, 10.5--74.3\% of memory regions remain unqueried and are never constructed, saving work beyond the reuse of previously constructed memories. Query-dense LoCoMo and the repeatedly accessed fact pool in SH-64K achieve high reuse, so their main benefit comes from amortizing constructed views. In contrast, the million-token and access-sparse LifeBench constructs only 25.7\% of its candidate regions, demonstrating the value of avoiding speculative memory generation. DetectiveQA memory is reset across ten books and each book contains only 6--10 queries, limiting the opportunity for amortization, yet 71.6\% of its regions remain untouched. LongMemEval-S falls between these regimes, benefiting from both reuse and selective construction. Together, these temporal results show that JIT memory generalizes across different memory scales and query distributions, saveing work through demand sparsity while exploiting causal reuse whenever relevant regions are revisited.

\subsubsection{Scaling with memory length.}
\begin{figure}[t]
    \centering
    \includegraphics[width=\columnwidth]{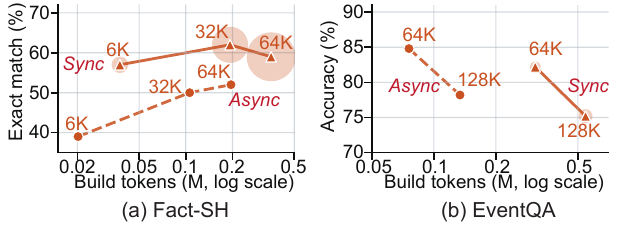}
    \caption{Performance under increasing memory lengths.}
    \label{fig:scaling_lengths}
\end{figure}

We analyze performance with increasing memory size using the varying-length memory settings provided by EventQA and Fact-SH. Detailed results are shown in Figure~\ref{fig:scaling_lengths}, where bubble area represents end-to-end latency. Across the evaluated memory lengths, asynchronous scheduling reduces build cost by about 45\% on Fact-SH and 75\% on EventQA, while keeping response latency below 0.4,s. Although accuracy does not decline systematically as memory grows, the different rankings are consistent with task requirements. Fact-SH benefits from consolidating conflicting facts before answering, whereas EventQA's next-event questions may benefit from the narrative details retained in the raw context by async scheduling.

\section{5\quad Conclusion}

% We present Build on Recall, an on-device agent memory framework that
% constructs persistent memories only when regions are activated by actual queries. Its prefix-aligned answer--construction pipeline removes construction from the response critical path while reusing shared KV states. Experiments across five datasets demonstrate substantially lower construction cost and sub-second latency while maintaining strong accuracy.

We present \textbf{\textit{Build on Recall}}, an on-device agent memory framework that constructs persistent memories only when regions are activated by actual queries. By using query access as posterior evidence of memory utility, the framework avoids unnecessary construction and amortizes one-time costs through cross-query reuse. Its prefix-aligned answer--construction pipeline further removes construction from the response critical path while reusing shared KV states. Experiments across six datasets demonstrate strong generality, substantially lower construction cost, and sub-second latency while maintaining competitive answer accuracy.


\section*{Acknowledgments}

This paper is supported in part by Beijing Natural Science Foundation (4262032, L2607007), and in part by the Chinese Academy of Sciences under grant No. XDB0660103, XDB0660200, XDB0660201, XDB0660202, in part by National Natural Science Foundation of China (NSFC) under grant 62202453, in part by Beijing Municipal Science and Technology Program under Grant Z241100004224012.

\bibliography{aaai2027}

@misc{memoryos,
      title={Memory OS of AI Agent}, 
      author={Jiazheng Kang and Mingming Ji and Zhe Zhao and Ting Bai},
      year={2025},
      eprint={2506.06326},
      archivePrefix={arXiv},
      primaryClass={cs.AI},
      url={https://arxiv.org/abs/2506.06326}, 
}

@misc{mem0,
      title={Mem0: Building Production-Ready AI Agents with Scalable Long-Term Memory}, 
      author={Prateek Chhikara and Dev Khant and Saket Aryan and Taranjeet Singh and Deshraj Yadav},
      year={2025},
      eprint={2504.19413},
      archivePrefix={arXiv},
      primaryClass={cs.CL},
      url={https://arxiv.org/abs/2504.19413}, 
}

@misc{A-mem,
      title={A-MEM: Agentic Memory for LLM Agents}, 
      author={Wujiang Xu and Zujie Liang and Kai Mei and Hang Gao and Juntao Tan and Yongfeng Zhang},
      year={2025},
      eprint={2502.12110},
      archivePrefix={arXiv},
      primaryClass={cs.CL},
      url={https://arxiv.org/abs/2502.12110}, 
}

@misc{memorybank,
      title={MemoryBank: Enhancing Large Language Models with Long-Term Memory}, 
      author={Wanjun Zhong and Lianghong Guo and Qiqi Gao and He Ye and Yanlin Wang},
      year={2023},
      eprint={2305.10250},
      archivePrefix={arXiv},
      primaryClass={cs.CL},
      url={https://arxiv.org/abs/2305.10250}, 
}

@misc{memgpt,
      title={MemGPT: Towards LLMs as Operating Systems}, 
      author={Charles Packer and Sarah Wooders and Kevin Lin and Vivian Fang and Shishir G. Patil and Ion Stoica and Joseph E. Gonzalez},
      year={2024},
      eprint={2310.08560},
      archivePrefix={arXiv},
      primaryClass={cs.AI},
      url={https://arxiv.org/abs/2310.08560}, 
}

@misc{lightmem,
      title={LightMem: Lightweight and Efficient Memory-Augmented Generation}, 
      author={Jizhan Fang and Xinle Deng and Haoming Xu and Ziyan Jiang and Yuqi Tang and Ziwen Xu and Shumin Deng and Yunzhi Yao and Mengru Wang and Shuofei Qiao and Huajun Chen and Ningyu Zhang},
      year={2026},
      eprint={2510.18866},
      archivePrefix={arXiv},
      primaryClass={cs.CL},
      url={https://arxiv.org/abs/2510.18866}, 
}

@misc{simplemem,
      title={SimpleMem: Efficient Lifelong Memory for LLM Agents}, 
      author={Jiaqi Liu and Yaofeng Su and Peng Xia and Siwei Han and Zeyu Zheng and Cihang Xie and Mingyu Ding and Huaxiu Yao},
      year={2026},
      eprint={2601.02553},
      archivePrefix={arXiv},
      primaryClass={cs.AI},
      url={https://arxiv.org/abs/2601.02553}, 
}

@misc{memrouter,
      title={MemRouter: Memory-as-Embedding Routing for Long-Term Conversational Agents}, 
      author={Tianyu Hu and Weikai Lin and Weizhi Zhang and Jing Ma and Song Wang},
      year={2026},
      eprint={2605.00356},
      archivePrefix={arXiv},
      primaryClass={cs.CL},
      url={https://arxiv.org/abs/2605.00356}, 
}

@misc{D-mem,
      title={D-MEM: Dopamine-Gated Agentic Memory via Reward Prediction Error Routing}, 
      author={Yuru Song and Qi Xin},
      year={2026},
      eprint={2603.14597},
      archivePrefix={arXiv},
      primaryClass={q-bio.NC},
      url={https://arxiv.org/abs/2603.14597}, 
}

@misc{A-mac,
      title={Adaptive Memory Admission Control for LLM Agents}, 
      author={Guilin Zhang and Wei Jiang and Xiejiashan Wang and Aisha Behr and Kai Zhao and Jeffrey Friedman and Xu Chu and Amine Anoun},
      year={2026},
      eprint={2603.04549},
      archivePrefix={arXiv},
      primaryClass={cs.AI},
      url={https://arxiv.org/abs/2603.04549}, 
}

@misc{RF-mem,
      title={Evoking User Memory: Personalizing LLM via Recollection-Familiarity Adaptive Retrieval}, 
      author={Yingyi Zhang and Junyi Li and Wenlin Zhang and Penyue Jia and Xianneng Li and Yichao Wang and Derong Xu and Yi Wen and Huifeng Guo and Yong Liu and Xiangyu Zhao},
      year={2026},
      eprint={2603.09250},
      archivePrefix={arXiv},
      primaryClass={cs.IR},
      url={https://arxiv.org/abs/2603.09250}, 
}

@misc{recmem,
      title={RecMem: Recurrence-based Memory Consolidation for Efficient and Effective Long-Running LLM Agents}, 
      author={Zijie Dai and Shiyuan Deng and Sheng Guan and Yizhou Tian and Xin Yao and Xiao Yan and James Cheng},
      year={2026},
      eprint={2605.16045},
      archivePrefix={arXiv},
      primaryClass={cs.CL},
      url={https://arxiv.org/abs/2605.16045}, 
}

@misc{budgetmem,
      title={Learning Query-Aware Budget-Tier Routing for Runtime Agent Memory}, 
      author={Haozhen Zhang and Haodong Yue and Tao Feng and Quanyu Long and Jianzhu Bao and Bowen Jin and Weizhi Zhang and Xiao Li and Jiaxuan You and Chengwei Qin and Wenya Wang},
      year={2026},
      eprint={2602.06025},
      archivePrefix={arXiv},
      primaryClass={cs.CL},
      url={https://arxiv.org/abs/2602.06025}, 
}

@misc{defermem,
      title={DeferMem: Query-Time Evidence Distillation via Reinforcement Learning for Long-Term Memory QA}, 
      author={Jianing Yin and Tan Tang},
      year={2026},
      eprint={2605.22411},
      archivePrefix={arXiv},
      primaryClass={cs.CL},
      url={https://arxiv.org/abs/2605.22411}, 
}

@misc{retain-or-consolidate,
      title={Retain or Consolidate? Budget-Dependent Operator Selection for Language Agent Memory}, 
      author={Qingcan Kang and Mingyang Liu and Shixiong Kai and Kaichao Liang and Zhentao Tang and Yuqi Cui and Tao Zhong and Mingxuan Yuan},
      year={2026},
      eprint={2607.17545},
      archivePrefix={arXiv},
      primaryClass={cs.AI},
      url={https://arxiv.org/abs/2607.17545}, 
}

@misc{sage,
      title={SAGE: A Novelty Gate for Efficient Memory Evolution in Agentic LLMs}, 
      author={Sijia Wang and Dhanajit Brahma and Ricardo Henao},
      year={2026},
      eprint={2605.30711},
      archivePrefix={arXiv},
      primaryClass={cs.CL},
      url={https://arxiv.org/abs/2605.30711}, 
}

@misc{paged-attention,
      title={Efficient Memory Management for Large Language Model Serving with PagedAttention}, 
      author={Woosuk Kwon and Zhuohan Li and Siyuan Zhuang and Ying Sheng and Lianmin Zheng and Cody Hao Yu and Joseph E. Gonzalez and Hao Zhang and Ion Stoica},
      year={2023},
      eprint={2309.06180},
      archivePrefix={arXiv},
      primaryClass={cs.LG},
      url={https://arxiv.org/abs/2309.06180}, 
}

@misc{dont-break-cache,
      title={Don't Break the Cache: An Evaluation of Prompt Caching for Long-Horizon Agentic Tasks}, 
      author={Elias Lumer and Faheem Nizar and Akshaya Jangiti and Kevin Frank and Anmol Gulati and Mandar Phadate and Vamse Kumar Subbiah},
      year={2026},
      eprint={2601.06007},
      archivePrefix={arXiv},
      primaryClass={cs.CL},
      url={https://arxiv.org/abs/2601.06007}, 
}

@inproceedings{agent-x, series={MobiSys ’26},
   title={Agent-X: Full Pipeline Acceleration of On-device AI Agents},
   url={http://dx.doi.org/10.1145/3745756.3809195},
   DOI={10.1145/3745756.3809195},
   booktitle={Proceedings of the 24th Annual International Conference on Mobile Systems, Applications and Services},
   publisher={ACM},
   author={Chung, Jinha and Shin, Byeongjun and Kim, Jiin and Rhu, Minsoo},
   year={2026},
   month=June, pages={144–157},
   collection={MobiSys ’26} }

@misc{kvflow,
      title={KVFlow: Efficient Prefix Caching for Accelerating LLM-Based Multi-Agent Workflows}, 
      author={Zaifeng Pan and Ajjkumar Patel and Zhengding Hu and Yipeng Shen and Yue Guan and Wan-Lu Li and Lianhui Qin and Yida Wang and Yufei Ding},
      year={2025},
      eprint={2507.07400},
      archivePrefix={arXiv},
      primaryClass={cs.DC},
      url={https://arxiv.org/abs/2507.07400}, 
}

@misc{pbkv,
      title={Efficient Serving for Dynamic Agent Workflows with Prediction-based KV-Cache Management}, 
      author={Haoyu Zheng and Fangcheng Fu and Jia Wu and Binhang Yuan and Yongqiang Zhang and Hao Wang and Yuanyuan Zhu and Xiao Yan and Jiawei Jiang},
      year={2026},
      eprint={2605.06472},
      archivePrefix={arXiv},
      primaryClass={cs.LG},
      url={https://arxiv.org/abs/2605.06472}, 
}

@misc{intentkv,
      title={IntentKV: Cross-Turn Intent-Aware KV Cache Pruning for Agent Inference}, 
      author={Junjie Li and Jiong Lou and Jie Li},
      year={2026},
      eprint={2606.09916},
      archivePrefix={arXiv},
      primaryClass={cs.LG},
      url={https://arxiv.org/abs/2606.09916}, 
}

@misc{memdecay,
      title={MemDecay: Region-Aware KV Cache Eviction for Efficient LLM Agent Inference}, 
      author={Venkatesha Matam and Keon Kim},
      year={2026},
      eprint={2607.10582},
      archivePrefix={arXiv},
      primaryClass={cs.LG},
      url={https://arxiv.org/abs/2607.10582}, 
}

@misc{locomo,
      title={Evaluating Very Long-Term Conversational Memory of LLM Agents}, 
      author={Adyasha Maharana and Dong-Ho Lee and Sergey Tulyakov and Mohit Bansal and Francesco Barbieri and Yuwei Fang},
      year={2024},
      eprint={2402.17753},
      archivePrefix={arXiv},
      primaryClass={cs.CL},
      url={https://arxiv.org/abs/2402.17753}, 
}

@misc{lifebench,
      title={LifeBench: A Benchmark for Long-Horizon Multi-Source Memory}, 
      author={Zihao Cheng and Weixin Wang and Yu Zhao and Ziyang Ren and Jiaxuan Chen and Ruiyang Xu and Shuai Huang and Yang Chen and Guowei Li and Mengshi Wang and Yi Xie and Ren Zhu and Zeren Jiang and Keda Lu and Yihong Li and Xiaoliang Wang and Liwei Liu and Cam-Tu Nguyen},
      year={2026},
      eprint={2603.03781},
      archivePrefix={arXiv},
      primaryClass={cs.AI},
      url={https://arxiv.org/abs/2603.03781}, 
}

@misc{memoryagentbench,
      title={Evaluating Memory in LLM Agents via Incremental Multi-Turn Interactions}, 
      author={Yuanzhe Hu and Yu Wang and Julian McAuley},
      year={2026},
      eprint={2507.05257},
      archivePrefix={arXiv},
      primaryClass={cs.CL},
      url={https://arxiv.org/abs/2507.05257}, 
}

@misc{longmemeval,
      title={LongMemEval: Benchmarking Chat Assistants on Long-Term Interactive Memory}, 
      author={Di Wu and Hongwei Wang and Wenhao Yu and Yuwei Zhang and Kai-Wei Chang and Dong Yu},
      year={2025},
      eprint={2410.10813},
      archivePrefix={arXiv},
      primaryClass={cs.CL},
      url={https://arxiv.org/abs/2410.10813}, 
}

@misc{detectiveqa,
      title={DetectiveQA: Evaluating Long-Context Reasoning on Detective Novels}, 
      author={Zhe Xu and Jiasheng Ye and Xiaoran Liu and Xiangyang Liu and Tianxiang Sun and Zhigeng Liu and Qipeng Guo and Linlin Li and Qun Liu and Xuanjing Huang and Xipeng Qiu},
      year={2025},
      eprint={2409.02465},
      archivePrefix={arXiv},
      primaryClass={cs.CL},
      url={https://arxiv.org/abs/2409.02465}, 
}

@misc{bge-m3,
      title={M3-Embedding: Multi-Linguality, Multi-Functionality, Multi-Granularity Text Embeddings Through Self-Knowledge Distillation}, 
      author={Jianlv Chen and Shitao Xiao and Peitian Zhang and Kun Luo and Defu Lian and Zheng Liu},
      year={2025},
      eprint={2402.03216},
      archivePrefix={arXiv},
      primaryClass={cs.CL},
      url={https://arxiv.org/abs/2402.03216}, 
}

@inproceedings{bleu,
    title = "{B}leu: a Method for Automatic Evaluation of Machine Translation",
    author = "Papineni, Kishore  and
      Roukos, Salim  and
      Ward, Todd  and
      Zhu, Wei-Jing",
    editor = "Isabelle, Pierre  and
      Charniak, Eugene  and
      Lin, Dekang",
    booktitle = "Proceedings of the 40th Annual Meeting of the Association for Computational Linguistics",
    month = jul,
    year = "2002",
    address = "Philadelphia, Pennsylvania, USA",
    publisher = "Association for Computational Linguistics",
    url = "https://aclanthology.org/P02-1040/",
    doi = "10.3115/1073083.1073135",
    pages = "311--318"
}

@misc{qwen3,
      title={Qwen3 Technical Report}, 
      author={Qwen Team},
      year={2025},
      eprint={2505.09388},
      archivePrefix={arXiv},
      primaryClass={cs.CL},
      url={https://arxiv.org/abs/2505.09388}, 
}

@inproceedings{eventqa, series={CIKM ’20},
   title={Event-QA: A Dataset for Event-Centric Question Answering over Knowledge Graphs},
   url={http://dx.doi.org/10.1145/3340531.3412760},
   DOI={10.1145/3340531.3412760},
   booktitle={Proceedings of the 29th ACM International Conference on Information amp; Knowledge Management},
   publisher={ACM},
   author={Souza Costa, Tarcísio and Gottschalk, Simon and Demidova, Elena},
   year={2020},
   month=Oct, pages={3157–3164},
   collection={CIKM ’20} }

\clearpage
\appendix

\section{A\quad Additional Method Details}
\refstepcounter{section}
\label{app:method}
\subsection{A.1\quad Practical Deployment Considerations}
\label{app:practical-deployment}
This section discusses practical considerations for integrating the proposed prefix-aligned answer-construction pipeline into an agent memory system.

\subsubsection{Raw-region and accuracy trade-off.}
Supplying raw regions whose constructed entries are not yet available allows the current query to access their evidence without waiting for construction. Raw regions are typically longer and less organized, and may either introduce distracting details or preserve evidence omitted during construction. The accuracy impact therefore depends on the task and the availability of constructed memory, as evaluated in the query-gap experiments.

\subsubsection{Region states and duplicate suppression.}
Each region has an \textit{unconstructed}, \textit{pending}, or \textit{constructed} state. An unconstructed region becomes pending when its construction task is enqueued; this state covers both queued and running tasks. Subsequent queries that access a pending region use its raw evidence without submitting duplicate construction tasks.

\subsubsection{Memory visibility and commit.}
Constructed entries become visible only after construction and indexing finish successfully. The entries and their source-region identifiers are committed together, and the region transitions from pending to constructed. Each query retrieves from the memory available at its retrieval snapshot and uses raw evidence for accessed regions that are not yet ready. It does not wait for pending construction to finish, although concurrent answering and construction can still compete for shared GPU resources.

\section{B\quad Experimental Details}
\refstepcounter{section}
\label{app:experiments}
\subsection{B.1\quad Datasets and Preprocessing}
\label{app:datasets}

For each dataset, we convert the official memory content into ordered raw records and construct query-independent regions while preserving its native temporal or structural boundaries. Dataset subsets and preprocessing configurations are summarized in Table~\ref{tab:dataset-preprocessing}.

\subsubsection{LoCoMo}
LoCoMo\cite{locomo} is a long-term conversational-memory benchmark built from ten multi-session conversations. Its questions cover factual, temporal, commonsense, and multi-hop reasoning over information distributed acrossdialogue sessions, together with an adversarial unanswerable category. We usethe ten-conversation release and evaluate the 1,540 questions in categories1--4; the 446 category-5 adversarial questions are outside our selected answerable-memory setting.

We preserve the original conversation, session, and temporal order and convert every two consecutive dialogue turns into one raw record containing the session timestamp, speaker names, and dialogue text, yielding 3,011 records. Chronologically adjacent records are grouped within each session using a weighted combination of BGE-M3\cite{bge-m3} similarity, keyphrase overlap, and lightweight entity/state overlap, with a merge threshold of 0.42 and caps of eight records or 768 estimated tokens per region. This produces 1,482 regions. The procedure follows the common LoCoMo setup of operating on ordered dialogue-level units while retaining session boundaries and timestamps; questions and QA metadata are not used to determine region boundaries.

\subsubsection{LifeBench}

LifeBench\cite{lifebench} evaluates personalized memory over full-year, multi-source digital traces. Each user is associated with dated mobile-phone artifacts, including messages, calls, calendar entries, notes, photos, application notifications,
and health records, and the questions mix concise open-ended answers with multiple-choice answers. We use the benchmark authors' Chinese LoCoMo-compatible release, covering all ten users and all 2,003 questions. Each user is treated as an independent memory instance.

We use the authors' LoCoMo-format release and treat each dated phone artifact as one raw record, preserving its user, date, and chronological order. This yields 127,372 records across ten users. Regions contain contiguous artifacts
from a single date: after reaching 400 tokens, a boundary is introduced when the adjacent-record BGE-M3 similarity falls below the per-user 20th percentile, with a hard cap of 700 tokens. The resulting partition contains 20,770 regions. This follows LifeBench's intended LoCoMo-style memory evaluation: the phone artifacts form the memory stream, while summary fields and QA annotations are not used for memory organization.

\begin{table*}[t]
  \centering
  
  \small
  \setlength{\tabcolsep}{4pt}
  \renewcommand{\arraystretch}{1.12}
  \begin{tabularx}{\textwidth}{@{}l p{3.05cm} p{3.20cm} X r r@{}}
    \toprule
    \textbf{Dataset} &
    \textbf{Evaluated subset} &
    \textbf{Raw record} &
    \textbf{Region construction} &
    \shortstack{\textbf{records}} &
    \textbf{Regions} \\
    \midrule
    LoCoMo &
    10 conversations; categories 1--4; 1,540 questions &
    Two consecutive dialogue turns with session time and speakers &
    Session-bounded contiguous topic regions; threshold 0.42; at most 8 pairs or 768 estimated tokens &
    3,011 & 1,482 \\

    LifeBench &
    locomo format; 10 users; 2,003 questions &
    One dated phone artifact &
    Same-date contiguous regions; semantic split after 400 tokens at the 0.20 adjacent-similarity quantile; 700-token cap &
    127,372 & 20,770 \\

    LongMemEval-S &
    5 contexts; 300 questions &
    One user exchange with following assistant turns; 512-token split cap &
    Session-bounded contiguous regions; 600--1,000 tokens; 0.20 adjacent-similarity quantile &
    3,854 & 1,838 \\

    Fact-SH &
    6K, 32K, and 64K; 300 questions &
    One numbered fact &
    Consecutive fixed pages capped at 256 Qwen tokens &
    7,345 & 517 \\

    DetectiveQA &
    10 books; 71 questions &
    Ordered paragraph groups targeting 180 tokens; 260-token cap &
    Chapter-bounded contiguous regions; 700--1,000 tokens; 0.20 adjacent-similarity quantile &
    4,695 & 1,120 \\

    EventQA &
    64K and 128K; 10 contexts; 1,000 questions &
    Ordered paragraph groups targeting 180 tokens; 260-token cap &
    Context-bounded contiguous narrative regions; 600--1,000 tokens &
    3,121 & 966 \\
    \bottomrule
  \end{tabularx}
  \caption{Dataset subsets and preprocessing configurations. Raw-record and region counts are aggregated over the evaluated subset.}
  \label{tab:dataset-preprocessing}
\end{table*}

\subsubsection{LongMemEval-S}
LongMemEval-S\cite{longmemeval,memoryagentbench} evaluates retrieval and reasoning over long, timestamped, multi-session chat histories. We use all the five  contexts, each containing 60 questions, for a total of 300 questions; each context is an independent memory instance.

We parse the public context as ordered timestamp--session pairs and form one raw record from each user turn together with its following assistant turns; exchanges longer than 512 approximate tokens are split in order. The five contexts contain 3,854 raw records. Regions remain within a session and preserve exchange order, using adjacent-record BGE-M3 similarity to introduce boundaries between 600 and 1,000 tokens at the 20th-percentile similarity threshold. This produces 1,838 regions and follows the MemoryAgentBench setup of using only the public role/content history and timestamps, without its support annotations.

\subsubsection{Fact-SH}
Fact-SH\cite{memoryagentbench} is the subset of MemoryAgentBench Fact Consolidation, where an ordered fact pool contains repeated or conflicting statements and questions ask for one consolidated relation. We evaluate the 6K, 32K, and 64K settings, with 100 questions at each length. The 262K variants are not included.

We parse every numbered statement as one atomic fact and preserve the supplied serial order, yielding 7,345 facts across the three evaluated lengths. Consecutive facts are greedily packed into fixed pages capped at 256 Qwen tokens, without semantic clustering or reordering, producing 517 regions. This matches the MemoryAgentBench conflict-resolution protocol: the ordered public fact pool is the memory input, while answers and support metadata are reserved for evaluation.

\subsubsection{DetectiveQA}
DetectiveQA\cite{detectiveqa,memoryagentbench} tests long-range understanding of complete detective novels through multiple-choice questions that require connecting evidence distributed across a book. We use all ten books and all 71 questions from the MemoryAgentBench Long-Range Understanding split, treating each book as an independent memory instance.

We preserve the numbered paragraph order of each book, split oversized paragraphs, and pack adjacent text into raw records targeting 180 tokens with a 260-token cap, yielding 4,695 records. Chapter headings define mandatory boundaries; within each chapter, adjacent-record BGE-M3 similarity introduces boundaries between 700 and 1,000 tokens at the 20th-percentile threshold. The resulting 1,120 regions retain the book's narrative order and follow the MemoryAgentBench use of the complete public novel as memory, without using answers or support evidence during organization.

\subsubsection{EventQA}
EventQA\cite{memoryagentbench} presents long book contexts and asks the model to select the next event from a list of candidates given a sequence of preceding events. We use the 64K and 128K sources from MemoryAgentBench Accurate Retrieval, each containing five independent contexts with 100 questions, for 1,000 questions in total.

We split each public book context at paragraph boundaries and greedily form ordered raw records with a 180-token target and a 260-token cap, yielding 3,121 records across the 64K and 128K sources. Contiguous records are grouped into 600--1,000-token narrative regions using adjacent-record BGE-M3 similarity, without crossing a book context, producing 966 regions. This follows the MemoryAgentBench Accurate Retrieval protocol by organizing only the public book text; preceding-event annotations, answers, and evidence metadata are not used to construct memory.

\subsection{B.2\quad Baselines and Implementation Details}
\label{app:baselines}

We implement all baselines from their released code and preserve their framework-specific memory construction, update, consolidation, and retrieval procedures. The adapters only convert each dataset into the input form expected by the corresponding framework and provide the benchmark-specific answer format. We use Qwen3-4B\cite{qwen3} as the local LLM and BGE-M3 for dense retrieval.

\subsubsection{Mem0}

Mem0\cite{mem0} converts incoming messages into concise factual memories with an LLM and stores them in a dense index. Its native inference path determines the memories to add, while retrieval selects memory entries relevant to the current question. For LoCoMo, we follow the official evaluation structure: dialogue sessions are inserted in chronological order, memories are maintained separately for the two participants, and the two user-specific stores are searched before answering.

For the other datasets, we retain the current Mem0 V3
single-pass additive extraction pipeline and dense retrieval,
and use one isolated Mem0 store for each sample or context.
The V3 pipeline natively extracts and appends new memories
without issuing automatic UPDATE or DELETE operations; we
do not override this behavior. LifeBench records are grouped chronologically into blocks and retrieved with top-30. LongMemEval-S uses its standard 4,096-token context chunks and top-100 retrieval. Fact Consolidation uses 256-token pages and top-50 retrieval, while DetectiveQA packs consecutive numbered paragraphs within each chapter into approximately 700--1,000-token blocks and retrieves top-50. In every case, each block is passed through Mem0 extraction before indexing, and the retrieved Mem0 entries, rather than the original full context, are supplied to the answer model.

\subsubsection{MemoryOS}

MemoryOS\cite{memoryos} organizes interactions into short-, mid-, and long-term memory. Evicted short-term interactions are grouped into mid-term pages, while long-term memory maintains user profiles and accumulated knowledge. Its retrieval combines page-level mid-term matching with long-term knowledge and uses an LLM to extract query keywords. MemoryOS is evaluated on LoCoMo, for which its dialogue-oriented lifecycle applies directly. We preserve short-to-mid eviction, continuity checking, page and meta-summary generation, heat-based organization, long-term profile updates, hierarchical retrieval, and the original answer-context composition.

\subsubsection{LightMem}

LightMem\cite{lightmem} reduces memory cost through pre-compression, topic segmentation, a sensory and short-term buffer, LLM-based fact extraction, and an offline consolidation stage that merges strongly related entries. Queries are answered from its consolidated dense memory. For LoCoMo, we retain the released conversation ingestion and offline-update procedure, process each sample independently, and use combined dense retrieval with top-60.

For LifeBench, phone records are inserted through the standard LightMem add interface. After all records of a sample have been ingested, we run the original offline update once and query the resulting consolidated collection. The pre-compressor, segmentation, fact extraction, and consolidation logic are unchanged; only the record renderer is adapted to represent the dataset fields as text. We use top-40 retrieval, selected as the fixed context-budget-matched setting for this dataset.

\subsubsection{RecMem}

RecMem\cite{recmem} maintains three complementary stores: a subconscious store for raw observations, an episodic store produced when recurrent observations trigger consolidation, and a semantic store containing extracted and refined facts. Its recurrence gate, episodic generation and merging, semantic extraction, and three-route retrieval are preserved. For LoCoMo, consecutive dialogue pairs and their timestamps are passed to the native $add_memory$ operation, and the answer stage retrieves raw, episodic, and semantic memories with top-k values of 4, 3, and 10, respectively.

For LifeBench, chronological records are packed into 700--1,000-token pages. Repeated or related pages can therefore activate RecMem consolidation exactly as repeated dialogue observations do. At query time, we retrieve top-1 raw, top-2 episodic, and top-6 semantic memories.

\subsubsection{SimpleMem}

SimpleMem\cite{simplemem} first transforms context windows into structured, information-dense memory entries. It stores semantic, lexical, and structured views, and its query-time pipeline uses LLM-based query planning, multi-view retrieval, and reflection to issue follow-up searches when the initial evidence is insufficient. We preserve structured memory generation, all three retrieval routes, query planning, and up to two reflection rounds. The answer is generated from the retrieved lossless restatements. For LoCoMo, each conversation is rebuilt as an independent memory instance and processed with the released planning-and-reflection workflow.

For the remaining datasets, only the construction windows are adapted to the natural input form. LifeBench uses non-overlapping windows of eight chronological phone records. LongMemEval-S uses non-overlapping 1,024-token windows, Fact Consolidation uses 256-token windows, and DetectiveQA uses chapter-bounded windows targeting 1,024 tokens. At query time, the native planner generates semantic, keyword, and structured searches, and the original reflection procedure may request additional evidence before answering. We retain the formal retrieval budgets of semantic top-6, keyword top-2, and structured top-2 for LifeBench, and semantic top-25, keyword top-5, and structured top-5 for the MemoryAgentBench tasks.

\subsubsection{On-device evaluation}
The Jetson AGX Orin evaluation uses Qwen3-4B INT4 AWQ with TensorRT-Edge-LLM, batch size 1, and 50\,W mode. F1 and BLEU-1 follow the same dataset-specific algorithms as the desktop evaluation, including option-label normalization for LifeBench multiple-choice predictions. Foreground latency is averaged over queries. Energy integrates three onboard INA3221 power rails sampled every 0.1\,s, and is averaged over the ten samples in kJ/sample. Build energy covers construction. Total energy covers the complete workload.

\subsubsection{Our method}
For each query, we independently retrieve from the fine-grained raw records and the currently constructed memory. The raw branch uses top-4 retrieval while the constructed
branch uses top-8. Retrieved raw records are mapped to their source regions for activation. When an activated region is supplied in full, raw records already contained in that
region are removed from the additional fine-grained evidence.

% Required packages:
% \usepackage{booktabs}
% \usepackage{tabularx}
% \usepackage{array}
% \usepackage{xcolor}
% \usepackage[most]{tcolorbox}
% \tcbuselibrary{listings}

% A simple rounded prompt box. Titles are placed outside the box.
\newtcolorbox{promptbox}{
    enhanced,
    colback=blue!2,
    colframe=blue!35!black,
    boxrule=0.6pt,
    arc=2mm,
    outer arc=2mm,
    boxsep=0pt,
    left=1.6mm,
    right=1.6mm,
    top=1.3mm,
    bottom=1.3mm,
    before skip=0.2em,
    after skip=0.6em,
    fontupper=\rmfamily\small,
    before upper={
     \setlength{\parindent}{0pt}
     \setlength{\parskip}{0pt}
    },
}

\newcommand{\promptheading}[1]{%
    \par\smallskip
    \noindent\textbf{#1}\par
    \vspace{0.2em}
}

\subsection{B.3\quad Prompt and Retrieval Alignment}
\label{app:alignment}

\subsubsection{Retrieval Alignment}

Memory frameworks produce retrieval units at different granularities. We therefore align the approximate number of retrieved tokens supplied to the answer model rather than requiring the same number of entries from every framework. The framework-specific top-$K$ values and input granularities are reported in Appendix B.2.

\subsubsection{Answer-Prompt Alignment}

Answer prompts are aligned in task semantics. Across frameworks, the answer prompt follows the same interface shown in Fig.~\ref{fig:answer-prompt}. Only the dataset-required output instruction changes. The important instructions used in our implementation are summarized in Table~\ref{tab:answer-instructions}.

\begin{figure*}[t]
\centering
\promptheading{Common Answer Prompt}
\begin{promptbox}
Use only the retrieved memory shown below. Do not use outside knowledge or invent unsupported information. Respect temporal order and explicit updates when relevant.
If the memory is insufficient, state that the answer cannot be determined.
Follow the output format required by the dataset.

\vspace{1em}

\textbf{\{Framework-native retrieved memory\}}\\[0.1em]
\textbf{\{Question\}}\\[0.1em]
\textbf{[Answer]:}

\end{promptbox}
\caption{Common answer-prompt interface used across memory frameworks.}
\label{fig:answer-prompt}
\end{figure*}

\begin{table}[t]
\centering

\footnotesize
\setlength{\tabcolsep}{3pt}
\renewcommand{\arraystretch}{1.08}
\begin{tabularx}{\columnwidth}{
    @{}
    >{\raggedright\arraybackslash}p{0.25\columnwidth}
    >{\raggedright\arraybackslash}X
    @{}
}
\toprule
Dataset & Answer instruction \\
\midrule
LoCoMo &
Resolve temporal updates from the retrieved personal history and answer in fewer than 5--6 words. \\

LifeBench &
For multiple-choice questions, output only one option letter; otherwise give a concise answer grounded in the retrieved records. \\

LongMemEval &
Answer from the retrieved conversation history as concisely as possible, using a single phrase when appropriate. \\

Fact-SH &
Resolve conflicts using the applicable fact with the largest serial number and output only the concise answer, or \texttt{Unknown}. \\

DetectiveQA &
Select exactly one provided choice using only the retrieved book passages. \\

EventQA &
Return exactly one event from the provided options using only the retrieved context. \\
\bottomrule
\end{tabularx}
\caption{Dataset-specific answer instructions.}
\label{tab:answer-instructions}
\end{table}

\subsubsection{Aligned Evaluation Prompt}

For LoCoMo and the open-ended LifeBench questions, all compared methods use the same frozen LLM-judge prompt and the same \texttt{CORRECT} or \texttt{WRONG} parser. The aligned template is reproduced in Fig.~\ref{fig:judge-prompt}.

\begin{figure*}[t]
\centering
\promptheading{Aligned LLM-Judge Prompt}
\begin{promptbox}
Your task is to label an answer to a question as CORRECT or WRONG. You will be given the following data:
\begin{itemize}
    \item[(1)] a question,
    \item[(2)] a gold answer,
    \item[(3)] a generated answer
\end{itemize}

which you will score as CORRECT or WRONG.
\vspace{1em}

The gold answer will usually be a concise and short answer that includes the referenced topic. The generated answer might be much longer, but you should be generous with your grading: as long as it touches on the same topic as the gold answer, it should be counted as CORRECT.

For time-related questions, the gold answer will be a specific date, month, year, etc. The generated answer may use a different date format or a relative-time expression. Count it as CORRECT when it refers to the same date or time period.
\vspace{1em}

\textbf{Question}: \{question\}\\[0.1em]
\textbf{Gold answer}: \{gold\_answer\}\\[0.1em]
\textbf{Generated answer}: \{generated\_answer\}\\[0.1em]

Return the label CORRECT or WRONG in JSON format with the key label. Do not include both labels.
\end{promptbox}
\caption{Aligned LLM-judge prompt for LoCoMo and open-ended LifeBench questions.}
\label{fig:judge-prompt}
\end{figure*}

\subsubsection{Baseline Construction Prompts}

Prompts that implement the baseline methods are not replaced. Mem0 retains its fact extraction and ADD-only operation prompts; MemoryOS retains continuity checking, page summarization, keyword extraction, and profile-update prompts; LightMem retains pre-compression, fact extraction, and offline consolidation prompts; RecMem retains recurrence-triggered episodic and semantic-memory prompts; and SimpleMem retains structured compression, query planning, and reflection prompts. These calls are part of the baseline mechanisms. We only adapt the names and rendering of input records when a dataset is not conversational.

\subsubsection{Just-in-time Construction Prompts}

Both async/sync method share the same content requirements. The dataset-specific construction outputs are constrained as shown in Table~\ref{tab:compiled-representations}. The templates in Fig.~\ref{fig:jit-prompts} show the LoCoMo atomic-memory form; the other adapters retain the same layout while substituting the representation listed in Table~\ref{tab:compiled-representations}.

\begin{table}[t]
\centering

\footnotesize
\setlength{\tabcolsep}{3pt}
\renewcommand{\arraystretch}{1.08}
\begin{tabularx}{\columnwidth}{
    @{}
    >{\raggedright\arraybackslash}p{0.25\columnwidth}
    >{\raggedright\arraybackslash}X
    @{}
}
\toprule
Dataset & Construction representation \\
\midrule
LoCoMo &
Self-contained atomic facts with source-pair provenance. \\

LifeBench &
A compact chronological event memory over a bounded set of phone records. \\

LongMemEval &
Self-contained conversation memories. \\

Fact-SH &
Atomic current facts that retain source serial numbers and resolve conflicts by recency. \\

DetectiveQA/ EventQA &
A factual narrative that preserves event order and uncertainty. \\
\bottomrule
\end{tabularx}
\caption{Dataset-specific memory representations.}
\label{tab:compiled-representations}
\end{table}

\begin{figure*}[t]
\centering

\promptheading{Synchronous Construction System Instruction}
\begin{promptbox}
You are a memory compiler. Convert a bounded dialogue region into a reusable, query-independent memory view. Preserve facts and provenance exactly. Never infer unstated facts.
\end{promptbox}

\promptheading{Synchronous Construction Main Message}
\begin{promptbox}
Compile the given region into reusable memories.
The output is query-independent. Process every SOURCE block in order.
\vspace{1em}

\textbf{Rules:}\\[0.1em]
[shared coverage, factuality, and provenance rules]\\[0.1em]
[dataset-specific output schema]
\vspace{1em}

\textbf{Region:}\\[0.1em]
[One Region]
\end{promptbox}

\promptheading{Byte-Identical Shared Prefix}
\begin{promptbox}
You are a careful personal memory assistant. The user message contains memory first and one task last. Use only the memory, preserve stated details, and follow the final task.
\vspace{1em}

\textbf{\# New Raw Memory Sections}\\[0.1em]
\#\# Memory Section 1\\[0.1em]
[SOURCE records in order]\\[0.1em]
\#\# End Memory Section 1\\[0.1em]
...\\[0.1em]
\#\# Memory Section N\\[0.1em]
[SOURCE records in order]\\[0.1em]
\#\# End Memory Section N\\[0.1em]
\textbf{\# End New Raw Memory Sections}

\vspace{1em}
...(specific tasks)
\end{promptbox}

\promptheading{Construction-Specific Suffix}
\begin{promptbox}
\textbf{\# Task:}\\[0.1em]
Create a reusable memory view of only Memory Section k above.
Other sections are not evidence for this view. Work through every SOURCE record in Memory Section k, one at a time and in order. Cite only SOURCE IDs from Memory Section k.

\vspace{1em}
\textbf{\# Rules}\\[0.1em]
[shared coverage, factuality, and output rules]
\end{promptbox}

\caption{Prompt layouts for synchronous construction and prefix-aligned asynchronous construction.}
\label{fig:jit-prompts}
\end{figure*}

Async method reverses this layout so that the raw memory is a reusable prefix shared by the answer request and every construction request. The answer request appends historical constructed memory, additional deduplicated raw evidence, the dataset-specific answer instruction, and the question. A construction request instead appends the section-selection task shown in Fig.~\ref{fig:jit-prompts}. Each construction completion therefore produces a view for one region, although all co-triggered regions remain in the common prefix. This prompt difference implements prefix reuse and source isolation.

\subsection{B.4\quad Metric Definitions and Token Accounting}
\label{app:metrics}

\subsubsection{Accuracy Metrics}
We use the evaluation protocol native to each benchmark whenever it provides an unambiguous deterministic target, and use a frozen LLM judge for open-ended answers whose correctness cannot be reliably determined by string matching. Let \(\hat{y}_i\) be the prediction for question \(i\), \(Y_i\) the set of accepted references, and \(N(\cdot)\) the normalization prescribed below. All reported dataset-level scores are macro averages over questions.

\textit{LLM-judged accuracy}. For open-ended evaluation, the same frozen judge prompt and judge model are used for every compared method. The judge receives only the question, reference answer, and generated answer and returns a binary correctness decision \(J_i\in\{0,1\}\). LLM-judged accuracy is
\[
\mathrm{Acc}_{\mathrm{judge}}=\frac{1}{n}\sum_{i=1}^{n}J_i.
\]
The primary LoCoMo and LifeBench overall, schedule-ablation, and on-device tables use DeepSeek-V4.1-Flash-1017 with thinking disabled and temperature zero. Appendix~C.6 reports GPT-6-Luna judgments on the same answers. For the values reported in the paper, we parse the returned JSON label and count only `CORRECT` as one; malformed responses, missing labels, and all other labels count as zero. Judge calls are evaluation-only: their tokens and latency are excluded from memory-system cost and answer latency.

\textit{Exact match}. Normalized exact match gives one point if the normalized prediction equals any accepted reference:
\[
\mathrm{EM}_i=\max_{y\in Y_i}\mathbb{1}\left[N(\hat{y}_i)=N(y)\right],
\mathrm{EM}=\frac{1}{n}\sum_{i=1}^{n}\mathrm{EM}_i.
\]
For the values reported in the paper, EM is implemented: text is lowercased, the English articles `a`, `an`, and `the` and ASCII punctuation are removed, and whitespace is normalized by tokenization. Fact-SH and EventQA receive one point when the resulting prediction exactly matches any accepted reference. DetectiveQA and the multiple-choice portion of LifeBench instead parse the generated option label and compare that label directly with the gold choice, rather than comparing the surrounding generated text.

For LifeBench F1 and BLEU-1 in both the desktop and on-device tables, multiple-choice predictions are normalized to parsed option labels before scoring; open-ended predictions are unchanged. This rule is applied uniformly to all compared methods.

\textit{F1}. Let \(A_i\) be the multiset of normalized units in the prediction, \(G_i(y)\) the multiset for reference \(y\), and \(O_i(y)\) their clipped multiset overlap. For each reference,
\[
P_i(y)=\frac{|O_i(y)|}{|A_i|}, R_i(y)=\frac{|O_i(y)|}{|G_i(y)|},
\mathrm{F1}_i(y)=\frac{2P_i(y)R_i(y)}{P_i(y)+R_i(y)}.
\]
LoCoMo uses word tokens after lowercasing, removing ASCII punctuation and the English articles `a`, `an`, and `the`, and splitting on whitespace. LifeBench uses characters after lowercasing and removing whitespace and English/Chinese punctuation. Both empty sequences receive one; a single empty sequence or zero overlap receives zero. Scores are averaged over questions.

\textit{BLEU-1}. BLEU-1 uses the same dataset-specific units and normalization as F1 and unigram clipped precision \(p_1\), with the standard brevity penalty \(\mathrm{BP}=\exp(\min(0,1-r/c))\), where \(c\) and \(r\) are the predicted and reference lengths:
\[
\mathrm{BLEU\mbox{-}1}=\mathrm{BP}\cdot p_1.
\]
Each prediction is compared with one complete gold-answer string, without smoothing, and scores are averaged over questions. Empty sequences follow the same rule as F1.

The metric used as the principal accuracy value depends on the benchmark. LoCoMo and LongMemEval-S use LLM-judged accuracy. LifeBench uses exact match for multiple-choice questions and LLM judgments for open-ended questions, pooling the resulting binary decisions into one combined accuracy. Fact-SH uses exact match in its scaling results, DetectiveQA uses parsed A--D choice accuracy, and EventQA uses normalized exact match.

\subsubsection{Token Accounting}
For an LLM request \(r\), let \(L_r\) denote the number of  prompt tokens after chat templating, \(H_r\) the prompt tokens served from the KV cache, \(P_r\) the prompt tokens that are actually computed during prefill, and \(D_r\) the decoded completion tokens. Thus,
\[
P_r=L_r-H_r,\quad C_r=L_r-H_r+D_r.
\]

We partition cost by the role of each model call:
\[
C_{\mathrm{build}}=\sum_{r\in\mathcal{R}_{\mathrm{build}}}(P_r+D_r),\quad
C_{\mathrm{answer}}=\sum_{r\in\mathcal{R}_{\mathrm{answer}}}(P_r+D_r)
\]
\[
C_{\mathrm{total}}=C_{\mathrm{build}}+C_{\mathrm{answer}}.
\]
Build cost includes every LLM call that constructs or updates memory, including eager preprocessing calls, query-triggered construction, and final background construction. Answer cost includes answer generation and query-time LLM calls for planning, reflection, or keyword extraction. Embedding, non-LLM retrieval, deterministic preprocessing, and evaluation-judge calls are excluded. Reported costs are cumulative over all questions and histories in each benchmark.

\subsubsection{KV-Cache Deduction}

Cache-hit tokens are excluded only from prefill compute, decoded tokens are always charged in full. This deduction includes reusable fixed template prefixes in repeated build or answer calls, as well as shared evidence prefixes across tasks. Only the reusable leading prefix is deducted.

For prefix-aligned answering and construction, the shared prefix is charged when first computed. Subsequent construction calls exclude its cached portion and charge their uncached suffixes and decoded memory entries.

\subsection{B.5\quad Latency Measurement}
\label{app:latency}

We measure user-visible(E2E) latency from the arrival of a query to the completion of the final answer. It includes retrieval and all operations that must finish before answer generation, including any intermediate LLM calls. Offline memory construction, evaluation by the LLM judge, and result saving are excluded.

\subsubsection{Our method} For the sync method, latency includes raw interactions retrieval, synchronous compilation of newly activated regions, and constructed memory retrieval, and answer generation. For async method, it includes raw and memory retrieval and answer generation; region construction performed after the answer is excluded because it does not delay the current answer.

\subsubsection{Mem0} Latency includes memory search and answer generation. For LoCoMo, searches over both user-specific memory stores are included. Memory extraction and update are performed during the construction phase and are excluded.

\subsubsection{MemoryOS} Latency includes hierarchical retrieval from mid- and long-term memory, the intermediate LLM call for query-keyword extraction, and final answer generation. Memory organization and profile construction are excluded as build operations.

\subsubsection{LightMem} Latency includes dense-memory retrieval and answer generation. Pre-compression, fact extraction, and offline consolidation are excluded as build operations.

\subsubsection{SimpleMem} Latency includes LLM-based query planning, semantic, lexical, and structured retrieval, reflection and any follow-up retrieval, and final answer generation. Structured memory construction is excluded as an offline build operation.

\subsubsection{RecMem} Latency includes question embedding, retrieval from the raw, episodic, and semantic memory stores, and answer generation. Recurrence-based consolidation and semantic-memory construction are excluded as build operations.

\section{C\quad Additional Experiments and Analyses}
\refstepcounter{section}
\label{app:additional_experiments}

This section supplements the main-paper experiments with structural ablations, access-pattern analysis, detailed query-gap results, scaling dynamics, a query-time baseline comparison, and judge-model checks.

\subsection{C.1\quad Additional Structural Ablations}
\label{app:structural_ablation}

Table~\ref{tab:structural_ablation} examines the contributions of persistent memory, dual-route retrieval, and region organization to answer accuracy on LoCoMo.

\begin{table}[t]
\centering
\small
\setlength{\tabcolsep}{4pt}
\renewcommand{\arraystretch}{1.08}
\begin{tabular}{lc}
\toprule
Method
& Accuracy $\uparrow$
\\
\midrule
Naive RAG
& 0.5034
\\
Eager Construction
& 0.5851
\\
Single-Search
& 0.5383
\\
Uniform Chunking
& 0.5436
\\
Ours-Sync
& 0.5831
\\
Ours-Async
& 0.5851
\\
Ours-Async w/o PA
& 0.5890
\\
\bottomrule
\end{tabular}
\caption{Ablation study on LoCoMo. Eager Construction materializes the full history; Single-Search retrieves only from constructed memory; Uniform Chunking replaces boundary-aware regions with fixed-size chunks.}
\label{tab:structural_ablation}
\end{table}

The full system achieves higher accuracy than Naive RAG, suggesting that persistent constructed memory complements direct retrieval from raw history. Single-Search removes the raw-history branch from the answer context, while Uniform Chunking replaces boundary-aware regions with fixed-size chunks. Both obtain lower accuracy, consistent with the importance of raw evidence for preserving details and coherent regions for memory construction. Ours-Sync and Ours-Async remain close to Eager Construction, suggesting that selective construction preserves answer quality.

\subsection{C.2\quad Memory-Access Patterns and First-Touch Analysis}
\label{app:static_access}

\begin{table}[!t]
\centering

\footnotesize
\setlength{\tabcolsep}{3pt}
\renewcommand{\arraystretch}{1.08}

\begin{tabular}{@{}lcccc@{}}
\toprule
Dataset
& \makecell{Region\\Triggers}
& \makecell{Reuse(\%)}
& \makecell{Warm\\Query(\%)}
& \makecell{Built\\Regions}
\\
\midrule
LoCoMo       & 10,311 & 87.50 & 60.60 & 1,289 \\
LifeBench    & 14,852 & 64.10 & 23.50 & 5,329 \\
LongMemEval-S & 1,916 & 48.70 &  8.70 &   982 \\
SH-64K       &  1,000 & 70.90 & 15.00 &   291 \\
DetectiveQA  &    480 & 33.80 &  4.20 &   318 \\
\bottomrule
\end{tabular}
\caption{Static memory-access statistics. \textit{RegionTriggers} count all region-access events, \textit{Reuse} measures the fraction served by regions constructed by earlier queries, \textit{WarmQuery} activate no new region, and \textit{BuiltRegions} count unique regions materialized over the complete workload.}
\label{tab:region_reuse}
\end{table}

\begin{table}[!t]
\centering
\small
\setlength{\tabcolsep}{3pt}
\begin{tabular*}{\columnwidth}{@{\extracolsep{\fill}}lcccc@{}}
\toprule
Dataset & Once & Twice & $\geq 3$ & Revisited \\
\midrule
LoCoMo & 12.0 & 10.4 & 77.6 & 88.0 \\
LifeBench & 55.9 & 16.8 & 27.3 & 44.1 \\
\bottomrule
\end{tabular*}
\caption{Region-access frequency among touched regions (\%). Revisited is the fraction accessed by at least two queries.}
\label{tab:first_touch}
\end{table}

% Enqueue the next wide table early for top-of-page placement.
\begin{table*}[!t]
\centering
\small
\setlength{\tabcolsep}{5pt}
\renewcommand{\arraystretch}{1.08}
\begin{tabular*}{\textwidth}{@{\extracolsep{\fill}}llcccc@{}}
\toprule
Dataset & Gap $g$ (s) & Accuracy & Latency (s)
& Ready reuse (\%) & Total cost (M tokens) \\
\midrule
\multirow{4}{*}{LoCoMo}
& Drained & 0.5851 & 0.159 & 100.0 & 2.72 \\
& 0 & 0.5961 & 0.283 & 3.8 & 6.87 \\
& 1 & 0.5955 & 0.254 & 35.7 & 5.81 \\
& 5 & 0.5857 & 0.183 & 90.1 & 3.48 \\
\midrule
\multirow{4}{*}{LifeBench}
& Drained & 0.4873 & 0.830 & 100.0 & 7.60 \\
& 0 & 0.4833 & 1.064 & 22.2 & 15.58 \\
& 5 & 0.5007 & 0.965 & 87.3 & 10.59 \\
& 10 & 0.5072 & 0.893 & 99.0 & 7.73 \\
\midrule
\multirow{4}{*}{Fact-SH-64K}
& Drained & 0.5200 & 0.202 & 100.0 & 0.426 \\
& 0 & 0.3500 & 0.372 & 0.6 & 0.999 \\
& 5 & 0.3700 & 0.341 & 24.3 & 0.898 \\
& 20 & 0.4500 & 0.246 & 82.7 & 0.606 \\
\bottomrule
\end{tabular*}
\caption{Closed-loop query-gap results. Fact-SH-64K accuracy uses exact match.}
\label{tab:query_gap_draft}

\end{table*}

\subsubsection{Analysis}

Table~\ref{tab:region_reuse} summarizes the static statistics of our methods. Across all five datasets, the number of built regions is substantially smaller than the total number of region triggers, with previously constructed regions serving 33.8--87.5\% of all accesses. This confirms that query-triggered memory views are not one-off artifacts but remain useful to subsequent queries. Meanwhile, the \textit{WarmQuery} is consistently lower than the region-level reuse rate, ranging from 60.6\% on query-dense LoCoMo to only 4.2\% on DetectiveQA. The difference reveals a prevalent mixed-access pattern: a query often reuses several constructed regions while also discovering new ones. Therefore, region-level JIT construction provides a finer-grained efficiency mechanism, which preserves and reuses previously constructed knowledge.

\subsubsection{Evidence for the first-touch trigger}

Table~\ref{tab:first_touch} shows that most touched LoCoMo regions are revisited, supporting construction on the first access to enable reuse from the next. Waiting for a second access would delay this opportunity. LifeBench has more one-off accesses, but only 25.7\% of candidate regions are constructed, so substantial speculative work is still avoided. These patterns motivate a simple, prediction-free trigger without implying that it is optimal for every workload.

% Enqueue later comparison tables early to avoid delayed floats.
\begin{table}[!t]
\centering
\small
\setlength{\tabcolsep}{3pt}
\begin{tabular*}{\columnwidth}{@{\extracolsep{\fill}}lcccc@{}}
\toprule
Method & \makecell{Training\\required} & Acc.
& \makecell{Total tokens\\(M)} & \makecell{Latency\\(s)} \\
\midrule
BudgetMem & Yes & 0.5848 & 5.08 & 0.77 \\
Ours & No & 0.5848 & 1.39 & 0.16 \\
\bottomrule
\end{tabular*}
\caption{Held-out LoCoMo comparison on samples 5--9. BudgetMem trains its router on samples 0--4; our method requires no router training.}
\label{tab:budgetmem}
\end{table}

\begin{table*}[!t]
\centering
\small
\setlength{\tabcolsep}{5pt}
\renewcommand{\arraystretch}{1.08}
\begin{tabular*}{\textwidth}{@{\extracolsep{\fill}}lcccc@{}}
\toprule
\multirow{2}{*}{Method}
& \multicolumn{2}{c}{LoCoMo} & \multicolumn{2}{c}{LifeBench} \\
\cmidrule(lr){2-3}\cmidrule(lr){4-5}
& DeepSeek & GPT & DeepSeek & GPT \\
\midrule
\rowcolor{gray!12}
\multicolumn{5}{l}{\textbf{Desktop overall comparison}} \\
MemoryOS & 0.4844 & 0.4442 & -- & -- \\
Mem0 & 0.6019 & 0.5474 & 0.5202 & 0.4818 \\
LightMem & 0.5227 & 0.4669 & 0.2252 & 0.2077 \\
RecMem & 0.5429 & 0.4818 & 0.4368 & 0.4044 \\
SimpleMem & 0.5539 & 0.5013 & 0.5057 & 0.4698 \\
Sync & 0.5831 & 0.5318 & 0.4833 & 0.4423 \\
Async & 0.5851 & 0.5416 & 0.4873 & 0.4578 \\
\midrule
\rowcolor{gray!12}
\multicolumn{5}{l}{\textbf{Desktop schedule and prefix-alignment ablation}} \\
Eager & 0.5851 & 0.5325 & 0.5132 & 0.4823 \\
Sync & 0.5831 & 0.5318 & 0.4833 & 0.4423 \\
Async & 0.5851 & 0.5416 & 0.4873 & 0.4578 \\
Async w/o PA & 0.5890 & 0.5448 & 0.4898 & 0.4538 \\
\midrule
\rowcolor{gray!12}
\multicolumn{5}{l}{\textbf{AGX Orin}} \\
Eager & 0.5766 & 0.5318 & 0.5237 & 0.4723 \\
Sync & 0.5747 & 0.5292 & 0.4918 & 0.4503 \\
Async & 0.5539 & 0.5149 & 0.4958 & 0.4538 \\
\bottomrule
\end{tabular*}
\caption{Judge-model comparison on identical saved answers. DeepSeek denotes DeepSeek-V4.1-Flash-1017, GPT denotes GPT-6-Luna.}
\label{tab:judge_comparison}
\end{table*}

\subsection{C.3\quad Detailed Query-Gap Results}
\label{app:query_gap_draft}

We evaluate asynchronous scheduling at different query densities by issuing each query $g$ seconds between queries, with $g=0$ representing back-to-back queries. Foreground answering and a FIFO background constructor share the same GPU, and pending regions remain available as raw evidence. We use all ten histories of LoCoMo and LifeBench and one Fact-SH-64K context with 100 questions. The drained reference waits for prior construction before admitting the next query, excluding this wait from response latency. Response latency includes constructed-memory retrieval, prompt assembly, server waiting, and answer generation. Ready reuse measures the fraction of repeated region accesses whose constructed views are available. Total cost includes answering and all triggered construction, including the final background drain, after deducting measured cache-hit input tokens.

Table~\ref{tab:query_gap_draft} shows that back-to-back queries often arrive before background construction finishes, increasing contention and repeated processing of raw evidence. Longer gaps improve ready reuse and bring response latency closer to the drained reference. On LoCoMo, ready reuse reaches 90.1\% at $g=5$; on LifeBench, it reaches 99.0\% at $g=10$. Fact-SH-64K also shows lower total cost as more construction finishes between queries. These results support exploiting user think time in personal-agent interactions, while exposing the additional contention under sustained back-to-back requests rather than assuming background work is free.

The accuracy effect depends on how well raw evidence substitutes for constructed memory. LoCoMo and LifeBench retain similar accuracy across the tested finite gaps, consistent with raw fallback preserving useful evidence. Fact-SH-64K is more sensitive to delayed consolidation, with exact match improving from 0.35 at $g=0$ to 0.45 at $g=20$, compared with 0.52 under drained admission. Its slower readiness recovery also indicates greater construction pressure. Thus, asynchronous scheduling offers a workload-dependent trade-off rather than a universal guarantee of unchanged accuracy.

\subsection{C.4\quad Additional Scaling Results}
\label{app:scaling}
\begin{figure}[t]
    \centering
    \includegraphics[width=\columnwidth]{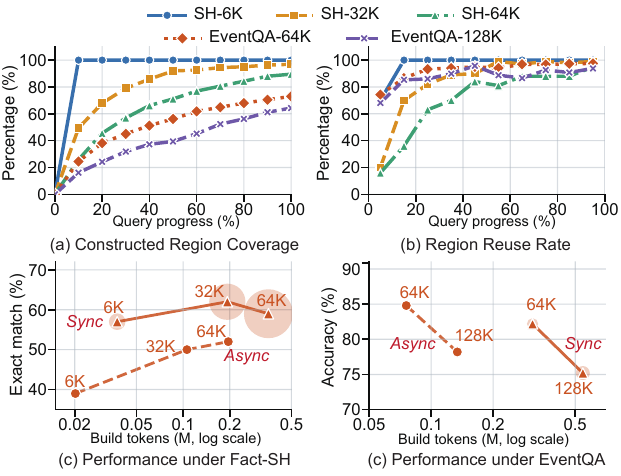}
    \caption{Full scaling results across memory lengths, including region coverage, reuse, and accuracy--cost trade-offs.}
    \label{scaling}
\end{figure}

We analyze performance with increasing memory size using the varying-length memory settings provided by EventQA and Fact-SH. Detailed results are shown in Fig.~\ref{scaling}.
Taken together, the static and dynamic results provide evidence that the asynchronous design remains stable as memory scale increases. Across all evaluated scales, async method preserves its two intended systems properties: build cost is consistently reduced (about 45\% on SH and 75\% on EventQA), while E2E latency remains in a narrow low range (0.17–0.37 s) even when sync method grows to multi-second latency. Accuracy is not invariant, but it does not exhibit a systematic scaling collapse: on SH, the async–sync exact-match gap narrows from 18 points at 6K to 7 points at 64K; on EventQA, async remains slightly more accurate than sync at both scales. The query-progress curves further explain this stability. Larger memories delay warm-up because more regions are first activated, yet reuse rises rapidly after the initial cold phase; importantly, EventQA reaches high reuse while leaving many regions unconstructed, showing that our method avoids speculative construction rather than simply shifting an eager build later in time. Thus, increasing memory size mainly changes the amount and timing of cold work, while the core reuse and answer-latency advantages of query-time construction persist.

\subsection{C.5\quad Comparison with BudgetMem}
\label{app:budgetmem}

BudgetMem\cite{budgetmem} uses a trained router to allocate query-time processing budgets and produces query-conditioned evidence for the current answer. Our method instead constructs query-independent, persistent memory for reuse across queries and requires no task-specific router training.

We train BudgetMem's PPO router on LoCoMo samples 0--4 and test both methods on samples 5--9, comprising 778 questions. We retain its native processing pipeline and use Qwen3-4B with thinking disabled and the same DeepSeek judge prompt for both methods. Reported tokens are cache-aware Qwen inference costs, excluding router training and auxiliary-model compute.

Table~\ref{tab:budgetmem} shows that both methods achieve 0.5848 accuracy on the held-out histories. Our method uses fewer inference tokens and provides lower response latency without task-specific router training, supporting the benefit of reusable memory over repeated query-time processing in this setting.

\subsection{C.6\quad Judge-Model Comparison}
\label{app:judge_comparison}

The main-paper experiments use DeepSeek-V4.1-Flash-1017 as the judge. To support reproducibility and check sensitivity to the judge model, we also evaluate the same saved answers with GPT-6-Luna, keeping the judge prompt unchanged and thinking disabled. Table~\ref{tab:judge_comparison} reports both sets of accuracy results.

Although absolute scores differ, accuracy rankings are broadly consistent across judges, including the ordering of our methods relative to the baselines. The main comparative conclusions therefore remain stable under the alternative judge.

\end{document}